\ifdefined\pdfoutput\pdfoutput=1\fi
\documentclass[11pt,letterpaper]{article}

\usepackage[margin=1in]{geometry}
\usepackage{lmodern}
\usepackage[T1]{fontenc}
\usepackage{amsmath,amssymb,amsthm,mathtools}
\usepackage{booktabs}
\usepackage{tabularx}
\usepackage{graphicx}
\usepackage{microtype}
\usepackage{xcolor}

\definecolor{primary}{RGB}{22,58,112}
\definecolor{accent}{RGB}{178,62,34}
\definecolor{forest}{RGB}{28,110,72}
\definecolor{softbg}{RGB}{242,246,252}
\definecolor{warnbg}{RGB}{253,245,242}
\definecolor{borderblue}{RGB}{180,198,226}

\usepackage[colorlinks=true,linkcolor=primary,citecolor=forest,urlcolor=primary,bookmarksnumbered=true,pdftitle={ScaleShift: Base-Two Wire Lower Bounds for Threshold Circuits},pdfauthor={Hanchao Zhou, Jialei Li}]{hyperref}

\newtheorem{theorem}{Theorem}[section]
\newtheorem*{theorem*}{Theorem}
\newtheorem{lemma}[theorem]{Lemma}
\newtheorem{corollary}[theorem]{Corollary}
\newtheorem{proposition}[theorem]{Proposition}
\theoremstyle{definition}
\newtheorem{definition}[theorem]{Definition}
\theoremstyle{remark}
\newtheorem{remark}[theorem]{Remark}

\newenvironment{algorithm}{\par\medskip\noindent}{\par\medskip}

\newcommand{\R}{\mathbb{R}}
\newcommand{\Z}{\mathbb{Z}}
\newcommand{\N}{\mathbb{N}}
\newcommand{\E}{\mathbb{E}}
\newcommand{\Var}{\mathrm{Var}}
\newcommand{\PARITY}{\mathrm{PARITY}}

\newcommand{\SAPAH}{\mathrm{SAPAH}}
\newcommand{\supp}{\mathrm{supp}}
\newcommand{\outdeg}{\mathrm{outdeg}}
\newcommand{\clip}{\mathrm{clip}}
\newcommand{\wt}{\mathrm{wt}}
\newcommand{\ind}[1]{\mathbf{1}\!\left[#1\right]}
\newcommand{\abs}[1]{\left|#1\right|}
\newcommand{\norm}[1]{\left\|#1\right\|}
\newcommand{\ip}[2]{\left\langle #1, #2 \right\rangle}

\title{ScaleShift: Base-Two Wire Lower Bounds for Threshold Circuits}
\author{Hanchao Zhou\thanks{Email: \texttt{zhouhanchao6@gmail.com}.} \and Jialei Li\thanks{Email: \texttt{gayly1421@gmail.com}.}}
\date{}

\begin{document}

\maketitle

\begin{abstract}
The known wire bounds for parity in constant-depth threshold circuits exhibit a gap in their dependence on depth: the excess exponent over one decays with base $1+\sqrt{2}$ in the lower bounds of Impagliazzo, Paturi, and Saks, and with the golden-ratio base in the constructions of Paturi and Saks. We introduce \textsc{ScaleShift}, a restriction for arbitrary real weights that partitions fixed weights into dyadic buckets and applies independent shifts before product rounding. This yields wire lower bounds with decay base two, even with unrestricted skip connections. Using the near-linear hypercube edge-slicing bound of Wang and Zhang at depth two, we obtain
$W\ge\widetilde{\Omega}(n^{1+1/(2^{d-1}-1)})$ for depth $d$, with the sharper statement $W\ge\Omega(n^2/\log n)$ at depth two and a logarithmic loss bounded independently of depth. The method also gives gate lower bounds of order $\widetilde{\Omega}(n^{2/(3d-4)})$ and formula leaf lower bounds of order $\widetilde{\Omega}(n^{1+2/(3d-4)})$, yielding polynomial formula--circuit separations at every fixed depth at least five. Finally, we show that the square-root read-degree dependence of the one-step restriction is optimal for constant-margin interior product rounding.
\end{abstract}

\section{Introduction}\label{sec:intro}

The complexity of computing parity in constant-depth linear threshold circuits depends on depth, the allowed weights, and whether complexity is measured by gates or wires. We study circuits with arbitrary real weights and unrestricted skip connections. Lower bounds whose excess exponent over one decays slowly with depth are also relevant to self-reducible bootstrapping and to threshold-circuit lower bounds for the symmetric-group word problem~\cite{Bar89,AK10,CT19}.

For parity, the layered unit-weight constructions of Paturi and Saks~\cite{PS94} have a wire exponent whose excess over one decays with base $\phi=(1+\sqrt{5})/2$. The lower bounds of Impagliazzo, Paturi, and Saks~\cite{IPS97} have decay base $1+\sqrt{2}$; uniform restriction analyses~\cite{CSS18} give the same base. We improve this lower-bound decay base to two.

Two difficulties arise when fractional-shift methods for hypercube slicing~\cite{Klein23,SX25} are applied to internal layers. A sparse layer can have more gates than variables, so discarding coordinates with large column mass may leave too few variables. Moreover, a gate with weights of very different magnitudes cannot be handled effectively with a single Euclidean normalization. We instead partition the weights into dyadic buckets and normalize each bucket separately in infinity norm. This construction uses the variable read-degree to bound coordinate fluctuations, without discarding variables during the fractional shift.

Our first result is a one-step elimination bound for layers with arbitrary real weights. Iterating the restriction gives decay base two, and stopping when two layers remain permits the use of the coordinate-difference reduction of Paturi and Saks~\cite{PS94}. In combination with the recent slicing result of Wang and Zhang~\cite{WZ26}, this gives the depth parameter $2^{d-1}-1$ and the depth-two lower bound $\Omega(n^2/\log n)$. The constants in the wire bound are independent of depth, giving superlinear wire complexity up to doubly logarithmic depth.

The second application concerns gate counts and threshold formulas. The gate count in a layer bounds its variable read-degree; for formulas, read-degree does not increase when a single-literal gate is folded. These observations give the gate and leaf bounds in Section~\ref{sec:bounds}. In particular, the formula lower bound polynomially exceeds the known circuit upper bound at every fixed depth $d\ge 5$.

Finally, we prove a limitation of the restriction: for suitable square sign matrices, constant-margin independent rounding cannot improve the square-root dependence on read-degree. We formulate a stronger sparse plank-avoidance hypothesis and describe its implications for wire complexity.

\section{Background and the Active-Plank Interface}\label{sec:background}

A linear threshold gate takes boolean inputs in $\{-1, +1\}^n$, weights them by arbitrary real numbers $w_1, \dots, w_n$, and outputs one precisely when the weighted sum reaches a real threshold $\theta$. A constant-depth threshold circuit arranges these gates into a directed acyclic graph of bounded path length from the inputs to a single top gate. Cross-layer skip connections from inputs or early layers directly to deeper layers are allowed without restriction. Whenever gate folding creates parallel wires between two nodes, we sum their real weights into a single wire and drop zero-weight edges. A threshold formula is the special case where every internal gate has fan-out at most one.

Multi-layer wire lower bounds simplify a parity circuit one bottom layer at a time while keeping parity intact on the surviving variables. Suppose every input variable feeds at most $D$ gates in the bottom layer. A random restriction keeps each variable alive independently in a surviving set $S$ with probability $q$ and fixes all remaining variables to boolean signs $z$. A bottom gate can remain non-constant across surviving inputs only when its fixed sum falls close enough to $\theta$ for the live weights to flip the sign. Specifically, the fixed assignment must land inside the \emph{active plank}
\begin{equation}\label{eq:plank}
\abs{\sum_{j \notin S} w_j z_j - \theta} \;\le\; \sum_{j \in S} \abs{w_j}.
\end{equation}
Any assignment landing outside the active plank~\eqref{eq:plank} locks the gate permanently to zero or one. Higher layers then absorb its constant output directly into their thresholds.

\begin{table}[!htbp]
\centering
\small
\resizebox{\textwidth}{!}{%
\begin{tabular}{@{}lcccc@{}}
\toprule
Restriction Paradigm & Arbitrary Real Weights & Zero Variable Peeling & Single-Step Survival & Wire Decay Base \\
\midrule
Uniform Random Signs~\cite{CSS18} & Yes & Yes & $\Theta(\sqrt{q})$ & $1 + \sqrt{2} \approx 2.414$ \\
Monotone Orientation~\cite{IPS97} & Yes & Yes & $\Theta(\sqrt{q})$ & $1 + \sqrt{2} \approx 2.414$ \\
Global Euclidean Shift~\cite{Klein23} & Single scale & No (peels heavy cols) & Fails on sparse layers & Depth 2 (no skip) \\
\textbf{ScaleShift (Ours)} & \textbf{Yes (dyadic $\ell_\infty$)} & \textbf{Yes} & \textbf{$\widetilde{O}(\sqrt{D}\,q)$} & \textbf{$2$ (all $d \ge 2$)} \\
\bottomrule
\end{tabular}%
}
\caption{Structural comparison of random-restriction paradigms on threshold layers of read-degree $D$ and survival rate $q$. Note: Global Euclidean shifts require far fewer gates than variables to avoid discarding sparse columns, whereas \textsc{ScaleShift} handles arbitrary real weights and skip connections across all depths (formal definitions appear in Appendix~\ref{app:prelim}).}
\label{tab:paradigms}
\end{table}

Table~\ref{tab:paradigms} contrasts how existing restrictions control the active plank~\eqref{eq:plank}. Once almost all bottom gates are forced outside their active planks, very few gates remain active with two or more live wires. Fixing every live input of those multi-variable active gates to plus one sacrifices only a tiny fraction of surviving variables. All remaining active bottom gates depend on just one live variable, so they compute single literals and fold cleanly into upstream layers as skip wires. Total circuit depth drops by one without increasing total wire count. Everything therefore comes down to minimizing how often fixed signs fall inside the active plank~\eqref{eq:plank}.

\section{Limitations of Single-Scale Restrictions}\label{sec:motivation}

To see why \textsc{ScaleShift} takes its exact form, we test three natural ways to push a sparse bottom layer outside the active plank~\eqref{eq:plank}. Each attempt uncovers a concrete geometric obstruction.

\subsection{Conflicting Sign Patterns in Monotone Restrictions}

A natural first idea is to bias fixed variables toward aligning with each gate's weight signs, which drives the monotone-orientation restrictions of Impagliazzo, Paturi, and Saks~\cite{IPS97}. When a variable feeds only gates that agree on its polarity, pushing that variable toward one sign drives every incident gate away from its threshold together.

Sign alignment breaks as soon as variables participate in sparse gates with mutually orthogonal sign rows. Partition the inputs into disjoint blocks of fan-in roughly inverse to the survival rate, and place read-degree many unit-weight gates with nearly orthogonal sign rows and threshold one-half on each block. No single sign orientation can bias more than a small fraction of orthogonal rows away from zero. For most gates in every block, the fixed sum acts like an unbiased random walk. It lands inside a narrow active plank with probability proportional to the square root of the survival rate. Keeping surviving active wires below the surviving input count then forces the survival rate down to inverse-square degree. Surviving wires entering the next layer shrink only by inverse degree, producing the classic degree recurrence with root $2.414$ (derived in Appendix~\ref{app:ips-ps}).

\subsection{Column Discarding in Sparse Layers}

Klein's fractional-shift method for hypercube edge slicing is a useful starting point~\cite{Klein23}. Given a collection of hyperplanes, Klein normalizes every normal vector to unit Euclidean length and discards coordinates whose total squared column mass exceeds a constant multiple of the average. He then shifts remaining coordinates along a random linear combination of the unit normals before rounding independently to a vertex.

Importing that global Euclidean recipe to an internal circuit layer fails because sparse layers lack rectangular slack. In global edge slicing, hyperplanes are far outnumbered by ambient coordinates, keeping average column mass tiny. Sauermann and Xu exploit that same rectangular slack to boost a secondary interior shift across surviving near-threshold hyperplanes~\cite{SX25}. An internal layer of bounded read-degree can nevertheless contain more gates than inputs, for example when the gates have small constant fan-in. Every gate then places large Euclidean mass on its inputs, every variable exceeds the column threshold, and coordinate discarding can remove all inputs. Even without peeling, a global step size small enough for read-degree leaves high-fan-in unit-weight gates with negligible Euclidean shift against order-one rounding noise.

\subsection{Weights at Different Scales}

One alternative is to normalize each gate vector in infinity norm by dividing by its largest weight magnitude. That modification eliminates coordinate peeling, yet arbitrary real weights immediately trigger a third failure mode: \emph{cross-scale masking} inside a single gate.

Consider a gate with one very large weight and many unit weights, with threshold equal to the large weight. Dividing the whole gate vector by the large weight sets the first entry to one while crushing every unit coordinate's entry nearly to zero. Shifting along this single vector nudges the large-weight coordinate slightly, yet leaves all unit coordinates completely unshifted. Whenever independent rounding sets the large-weight coordinate to plus one, the large threshold cancels out and exposes an unshifted majority gate on thousands of unit inputs.

Slicing each gate's fixed weights into powers-of-two magnitude buckets resolves both small-fan-in and extreme-weight regimes at once. Every non-empty dyadic bucket receives its own infinity-norm vector and independent random scalar, shifting the unit weights collectively in proportion to their own count. Ordering all buckets from heaviest to lightest also creates a case distinction around the dominant surviving bucket carrying the largest live weight mass. If that dominant bucket sits at a shallow scale index, its own independent nudge controls the entire plank width up to a logarithmic factor. If it sits deep down the scale list, dozens of far heavier buckets above it must be completely fixed, forming a binary sign cascade that almost never lands near the threshold.

\section{The ScaleShift Multiscale Restriction}\label{sec:method}

We now define \textsc{ScaleShift} for an arbitrary-real-weight threshold layer of maximum read-degree $D$.

\subsection{Dyadic Infinity-Norm Fractional Shift and Box Feasibility}

Consider a bottom layer of real-weighted threshold gates of fan-in at least two on $n$ variables, where each input feeds at most $D$ gates. We first keep each input alive independently in $S$ at rate $q$. For every gate $g$ retaining at least one live input, we partition its fixed coordinates outside $S$ into pairwise disjoint \emph{dyadic weight buckets} indexed by integer scales $\ell$, grouping fixed weights whose magnitudes lie in $[2^\ell, 2^{\ell+1})$.

\begin{algorithm}
\textbf{Algorithm 1: ScaleShift Single-Step Layer Reduction}\\[3pt]
{\small
\textbf{Input:} Depth-$d$ threshold circuit computing parity on $n$ inputs; bottom incoming wires $W_1 \le W$; survival rate $q$.\\
\textbf{Output:} Depth-$(d-1)$ threshold circuit computing parity (up to sign) on $n' \ge 0.3\, q n$ inputs with at most $W$ total wires.
\begin{enumerate}\setlength{\itemsep}{2pt}\setlength{\parskip}{0pt}
  \item \textbf{Degree cap \& trivial-gate folding:} Fix to $+1$ the at most $0.1 n$ variables whose bottom read-degree exceeds $D = \max(1, 10 W_1/n)$. Absorb fan-in-$0$ bottom gates into higher thresholds and fold fan-in-$1$ bottom gates into skip wires, merging parallel edges.
  \item \textbf{Oblivious survivor sampling \& dyadic bucketing:} Sample surviving inputs $S$ independently at rate $q$. Partition each gate's fixed weights outside $S$ into disjoint dyadic buckets $2^\ell \le \abs{w_{g,j}} < 2^{\ell+1}$ and normalize each non-empty bucket vector $v_{g,\ell}$ by $2^{\ell+1}$ so nonzero entries lie in $(-1, -1/2] \cup [1/2, 1)$.
  \item \textbf{Multiscale shift \& product rounding:} Sample independent scalars $\alpha_{g,\ell} \sim U[-1,1]$, form the fractional shift $X$ via~\eqref{eq:shift} with step size $\eta = (20\sqrt{D\ln n})^{-1}$, clip coordinates to $[-1/2, 1/2]$, and round each fixed variable $z_j \in \{-1, +1\}$ independently with mean equal to its clipped shift.
  \item \textbf{Clean-up \& depth collapse:} Select a deterministic pair $(S, z)$ via joint Markov bounds, fix surviving inputs of active multi-variable bottom gates to $+1$, absorb constant gates, and fold active single-literal gates into upstream layers (Lemma~\ref{lem:step} in Appendix~\ref{app:wires}).
\end{enumerate}
}
\end{algorithm}

For each non-empty bucket $(g, \ell)$, dividing its weights by $2^{\ell+1}$ produces an infinity-norm vector $v_{g,\ell}$ supported strictly on that bucket with nonzero entries of magnitude at least one-half and less than one. Drawing an independent uniform scalar $\alpha_{g,\ell}$ in $[-1, 1]$ for every non-empty bucket, we define the fractional shift vector on fixed coordinates by
\begin{equation}\label{eq:shift}
X \;=\; \eta \sum_{g,\, \ell} \alpha_{g,\ell}\, v_{g,\ell}, \qquad \eta \;=\; \frac{1}{20\sqrt{D \ln n}}.
\end{equation}
Algorithm~1 shows how~\eqref{eq:shift} drives a complete layer-reduction step. The shift stays inside the box $[-1/2, 1/2]$ simultaneously with high probability because a gate's dyadic buckets are disjoint, any variable belongs to at most one bucket per incident gate. Each coordinate of $X$ therefore sums at most $D$ independent zero-mean terms bounded by $\eta$, keeping every entry within one-half in magnitude except with negligible probability $2 n^{-49}$ (Lemma~\ref{lem:box} in Appendix~\ref{app:single-step}). Clipping coordinates to $[-1/2, 1/2]$ and rounding each fixed variable independently to a boolean sign matching that mean preserves rounding variance at least three-quarters on every fixed input.

\subsection{Two-Path Scale Analysis and Single-Step Elimination}

To bound how often a gate of fan-in at least two lands in its active plank~\eqref{eq:plank}, we order all of its non-empty dyadic buckets from heaviest to lightest weight scale before sampling survivors. We then identify the \emph{dominant surviving bucket}, defined as the earliest bucket whose live variables contribute the largest total weight magnitude. Summing geometric tails shows that this single dominant bucket controls the entire active plank width up to a logarithmic factor (Lemma~\ref{lem:prefix}(1) in Appendix~\ref{app:single-step}). We split the analysis into two paths around a polylogarithmic bucket-index cutoff proportional to squared log-dimension.

In \textbf{Path~A (Shallow Scale)}, the dominant surviving bucket sits among the gate's first squared-logarithmically many buckets. Conditioning on all outside shift scalars and outside rounded signs isolates that dominant bucket's own uniform scalar. Because every fixed weight in the normalized bucket has magnitude at least one-half, sweeping that scalar moves the bucket's mean linearly with bucket size. Independent rounding around that mean fluctuates at the square root of bucket size by the Gaussian approximation of Berry and Esseen~\cite{Berry41,Esseen45,She10}. Multiplying the shift-window probability by the rounding probability cancels the bucket size upon averaging over survivor sets, yielding single-gate survival proportional to square-root read-degree times the survival rate.

In \textbf{Path~B (Deep Scale)}, the dominant surviving bucket lies beyond the polylogarithmic cutoff. A greedy scale-gap pass extracts a chain of logarithmically many heavier buckets separated by polynomial weight ratios. None of those heavy buckets can hold a live input without beating the dominant bucket's live weight, so every bucket in the chain is completely fixed. Revealing one fixed sign per chain bucket from heaviest to lightest shifts the running sum by more than twice the remaining tail plus plank width at each step. At most one sign choice stays compatible per reveal, occurring with probability at most three-quarters inside the interior box and driving deep-scale survival below $n^{-30}$. Summing across shallow indices establishes our single-step elimination theorem (proved in Appendix~\ref{app:single-step}).

\begin{theorem}[Single-Step ScaleShift Restriction]\label{thm:single-step}
Let $L_1$ be an arbitrary-real-weight threshold layer on $n \ge 16$ variables with maximum variable read-degree $D \ge 1$ and every gate of fan-in $f \ge 2$. For any survival rate $q \in (n^{-1}, (80\ln n)^{-1}]$, sampling surviving inputs $S \sim \mathrm{Bern}(q)^n$ and fixed signs $z$ via ScaleShift satisfies, for an absolute constant $C \ge 1$ and every gate $g$ in $L_1$:
\begin{enumerate}
  \item Gate survival in the active plank~\eqref{eq:plank} with at least one live input has probability at most $C (\log n)^7 \sqrt{D}\, q$;
  \item Expected surviving wires in $g$ when $g$ stays in the active plank with at least two live inputs is at most $C (\log n)^8 f \sqrt{D}\, q^2$.
\end{enumerate}
\end{theorem}

\section{Wire, Gate, and Formula Lower Bounds}\label{sec:bounds}

Theorem~\ref{thm:single-step} drives multi-layer inductions for general circuit wires, gate counts, and bounded-fan-out formulas. Complete constant-tracking proofs appear in Appendices~\ref{app:wires} and~\ref{app:gates-formulas}.

\subsection{Base-Two Wire Lower Bounds for General Threshold Circuits}

To peel the bottom layer of a parity circuit, Algorithm~1 first fixes the top tenth of high-degree inputs so maximum bottom read-degree is linear in average bottom degree. Setting the survival rate inversely proportional to read-degree to the three-halves power ensures via Theorem~\ref{thm:single-step}(2) that active multi-variable gates touch far fewer live inputs than survive overall. Fixing those few inputs to plus one eliminates every multi-variable bottom gate, while active single-literal gates fold into skip wires.

Dividing the reduced circuit's bottom incoming wires by the surviving input count produces a clean cancellation. The survival rate cancels from numerator and denominator, scaling the next layer's degree by total-wires-per-input times square-root read-degree. Across multiple layers, degree exponents evolve along a two-term linear recurrence whose dominant root is exactly two rather than $2.414$. Iterating \textsc{ScaleShift} alone down to depth one already achieves decay base two at every depth, giving wire exponent five-thirds at depth two.

Stopping \textsc{ScaleShift} at depth two gives a stronger bound. Coordinate-difference elimination~\cite{PS94} removes direct input-to-output wires and shows that the read-degree of every input in the bottom layer is at least half the minimum slicing number of the cube in one fewer dimension (Lemma~\ref{lem:ps94-skip}). Wang and Zhang~\cite{WZ26} proved $S(m)=\Omega(m/\log m)$ for arbitrary affine hyperplanes. Combining these two facts gives a nearly quadratic depth-two wire bound and simplifies the exponent sum at every depth:
\begin{equation}\label{eq:main-wire}
W \;\ge\; c\frac{n^{1+1/\Sigma_{d-1}}}{(\log n)^{15/2-13/(2\Sigma_{d-1})}},
\qquad \Sigma_{d-1}=2^{d-1}-1.
\end{equation}

\begin{theorem}[Depth-$d$ Wire Lower Bound]\label{thm:main}
There exist absolute constants $c>0$ and $n_0\in\N$ independent of $d$ such that for every integer $d\ge 2$ and every $n\ge n_0$, any depth-$d$ linear threshold circuit with arbitrary real weights and arbitrary skip connections computing parity on $n$ bits satisfies~\eqref{eq:main-wire}. At $d=2$ this is $W\ge c n^2/\log n$. For each fixed $d\ge 2$ and all sufficiently large $n$, it implies $W\ge n^{1+2^{1-d}}$.
\end{theorem}

\begin{table}[!htbp]
\centering
\small
\resizebox{\textwidth}{!}{%
\begin{tabular}{@{}lcccc@{}}
\toprule
Depth & Prior Bound~\cite{IPS97} & Standalone \textsc{ScaleShift} & Full \textsc{ScaleShift} & Upper Bound~\cite{PS94} \\
\midrule
$d = 2$ & $\Omega(n^{3/2})$ & $\Omega(n^{5/3}/\log^6 n)$ & $\Omega(n^2/\log n)$ & $O(n^2)$ \\
$d = 3$ & $\Omega(n^{7/6})$ & $\widetilde{\Omega}(n^{19/15})$ & $\widetilde{\Omega}(n^{4/3})$ & $O(n^{3/2})$ \\
$d = 4$ & $\Omega(n^{17/16})$ & $\widetilde{\Omega}(n^{77/69})$ & $\widetilde{\Omega}(n^{8/7})$ & $O(n^{5/4})$ \\
$d = 5$ & $\Omega(n^{41/40})$ & $\widetilde{\Omega}(n^{307/291})$ & $\widetilde{\Omega}(n^{16/15})$ & $O(n^{8/7})$ \\
$d = 6$ & $\Omega(n^{99/98})$ & $\widetilde{\Omega}(n^{1229/1197})$ & $\widetilde{\Omega}(n^{32/31})$ & $O(n^{13/12})$ \\
\bottomrule
\end{tabular}%
}
\caption{Wire bounds for parity with arbitrary real weights and skip connections. The standalone restriction runs for $d-1$ steps; the full bound uses $d-2$ steps followed by~\cite{PS94,WZ26}.}
\label{tab:wires}
\end{table}

Table~\ref{tab:wires} compares Theorem~\ref{thm:main} against prior lower and upper bounds across depths two through six. Because all constants in~\eqref{eq:main-wire} are uniform in depth, super-linear wire bounds hold all the way up to doubly logarithmic depth (Corollary~\ref{cor:superconst} in Appendix~\ref{app:wires}). Encoding permutations on five elements with seven bits each also reduces parity to the symmetric-group word problem without adding merged wires. Our base-two lower bound therefore transfers directly to a canonical complete problem for logarithmic-depth circuits~\cite{Bar89,AK10,CT19}.

\subsection{Gate Counts and Formula--Circuit Separation}

A layer's gate count bounds its variable read-degree. By Theorem~\ref{thm:single-step}(1), a restriction at rate inversely proportional to the three-halves power of the layer size (up to logarithmic factors) makes the expected number of surviving gates small. Repeating this procedure gives a gate lower bound without degree pruning; terminating at depth two and applying Lemma~\ref{lem:ps94-skip} gives
\[
G\;\ge\;1+\Omega\left(\frac{n^{2/(3d-4)}}{(\log n)^{(14d-26)/(3d-4)}}\right)
\]
for arbitrary skip connections (Corollary~\ref{cor:no-io-skip-gates}). The standalone gate bound is recorded in Corollary~\ref{cor:gates}.

For formulas, folding a gate of fan-in one into its unique successor cannot increase an input's total leaf count. A single initial pruning therefore suffices to bound read-degree in every later step. Again using the depth-two bound~\cite{PS94,WZ26} gives
\begin{equation}\label{eq:formula-main}
L\;\ge\;c'\frac{n^{1+2/(3d-4)}}{(\log n)^{(16d-30)/(3d-4)}}.
\end{equation}
The dependence on the fan-out cap for bounded-fan-out circuits is given in Corollary~\ref{cor:bounded-fanout}.

\begin{theorem}[Threshold-Formula Lower Bound and Circuit Separation]\label{thm:formulas}
There exist absolute constants $c'>0$ and $n_1\in\N$ independent of $d$ such that for every $n\ge n_1$ and $d\ge 2$, every depth-$d$ arbitrary-real-weight threshold formula computing $n$-bit parity has leaf size satisfying~\eqref{eq:formula-main}. For every fixed $d\ge 5$, the lower bound polynomially exceeds the wire count of the strictly layered depth-$d$ unit-weight parity circuits of~\cite{PS94}.
\end{theorem}

\begin{table}[!htbp]
\centering
\small
\resizebox{\textwidth}{!}{%
\begin{tabular}{@{}lccccc@{}}
\toprule
Depth & Prior Gates~\cite{IPS97} & Standalone Gates & Full Gates & Gate UB~\cite{SRK91,BBL92} & Formula Leaves \\
\midrule
$d=2$ & $\Omega(n^{1/2})$ & $\widetilde{\Omega}(n^{2/3})$ & $\Omega(n/\log n)$ & $O(n)$ & $\Omega(n^2/\log n)$ \\
$d=3$ & $\Omega(n^{1/4})$ & $\widetilde{\Omega}(n^{1/3})$ & $\widetilde{\Omega}(n^{2/5})$ & $O(n^{1/2})$ & $\widetilde{\Omega}(n^{7/5})$ \\
$d=4$ & $\Omega(n^{1/6})$ & $\widetilde{\Omega}(n^{2/9})$ & $\widetilde{\Omega}(n^{1/4})$ & $O(n^{1/3})$ & $\widetilde{\Omega}(n^{5/4})$ \\
$d=5$ & $\Omega(n^{1/8})$ & $\widetilde{\Omega}(n^{1/6})$ & $\widetilde{\Omega}(n^{2/11})$ & $O(n^{1/4})$ & $\widetilde{\Omega}(n^{13/11})$ \\
$d=6$ & $\Omega(n^{1/10})$ & $\widetilde{\Omega}(n^{2/15})$ & $\widetilde{\Omega}(n^{1/7})$ & $O(n^{1/5})$ & $\widetilde{\Omega}(n^{8/7})$ \\
\bottomrule
\end{tabular}%
}
\caption{Gate and formula-leaf lower bounds for parity with arbitrary real weights and skip connections. The full gate bound terminates at depth two. Exact logarithmic exponents are given in Appendix~\ref{app:gates-formulas}.}
\label{tab:gates-formulas}
\end{table}

At depth five, the formula exponent $13/11$ exceeds the circuit wire exponent $8/7$ by $3/77$. The same polynomial separation holds for each fixed depth at least five (Corollary~\ref{cor:sep}).

\section{Operating Boundaries, Rounding Limits, and Edge Slicing}\label{sec:boundaries}

Having lowered the multi-layer wire decay base from $2.414$ to $2$, we ask whether a sharper fractional shift inside the hypercube could beat the square-root degree factor in Theorem~\ref{thm:single-step}. We prove that no constant-margin interior product-rounding scheme can surpass that rate, and characterize what a stronger single-step bound would imply.

\subsection{Optimality Among Constant-Margin Interior Product-Rounding Schemes}

\textsc{ScaleShift} belongs to the general class of \emph{interior product-rounding schemes} with constant boundary margin. Such a scheme samples surviving inputs obliviously at rate $q$, picks an arbitrary circuit-dependent fractional shift bounded away from plus or minus one by a constant margin, and rounds fixed coordinates independently matching that shift. Theorem~\ref{thm:interior-barrier} shows that square-root read-degree overhead is optimal across this entire family.

\begin{theorem}[Interior Product-Rounding Barrier]\label{thm:interior-barrier}
For every interior margin $\gamma \in (0, 1)$, there exist positive constants $c_0(\gamma)$ and $D_0(\gamma)$ such that for every degree $D \ge D_0(\gamma)$, every $n \ge 2 D$, and every survival rate $q \in (0, (10 D)^{-1}]$, there is a unit-weight threshold layer on $n$ variables of uniform fan-in $D$, maximum read-degree $D$, and wire count $W = \Theta(n D)$ on which every margin-$\gamma$ interior product-rounding scheme leaves on average at least $c_0(\gamma)\sqrt{D}\, q$ fraction of gates active with live inputs, and at least $c_0(\gamma) W \sqrt{D}\, q^2$ expected surviving wires in active multi-variable gates.
\end{theorem}

The lower-bound layer partitions the inputs into disjoint square blocks of size equal to the read-degree, placing a bounded-spectral-norm sign matrix of threshold one-half gates on each block. Bounded operator norm prevents any interior shift vector from pushing more than half of a block's gates beyond square-root-degree mean shift. Meanwhile, staying a constant margin away from the cube boundary preserves linear rounding variance across fixed coordinates. Fourier inversion on the parity-matched integer lattice point zero or one then forces at least an inverse-square-root hit rate across half the block whenever a live input survives (proved in Appendix~\ref{app:barrier-sapah}).

Theorem~\ref{thm:interior-barrier} delineates three precise operating boundaries where the square-block barrier breaks:
\begin{itemize}
  \item \textbf{Boundary freezing and discrete vertices:} Our prefactor decays exponentially as the boundary margin vanishes because rounding variance disappears at hypercube corners. On Sylvester Hadamard square blocks of even power-of-two size, picking a discrete bent-function vertex sets every inner product to exact square-root-degree magnitude and leaves zero active gates (Remark~\ref{rem:sticky} in Appendix~\ref{app:barrier-sapah}). Extending discrete corner selection to arbitrary real-weighted blocks must navigate the non-convex complement of central slabs rather than a single convex discrepancy body~\cite{Banaszczyk98,LM12,Rothvoss14,BDG18}.
  \item \textbf{Rectangular spectrally incoherent layers:} The barrier relies on square blocks where gate fan-in equals variable read-degree. When a unit-weight layer is spectrally incoherent and fan-in exceeds read-degree by a squared-logarithmic factor, far fewer gates exist than variables. A randomized pseudoinverse shift then collapses all gates at once inside the interior box, forcing nearly quadratic depth-two wires (Theorem~\ref{thm:incoherent} in Appendix~\ref{app:incoh-sx}).
  \item \textbf{Correlated rounding or adaptive survivors:} Coupling survivor selection to gate weights or correlating rounded signs across coordinates exits independent product rounding, provided correlation does not inflate multi-variable active wires.
\end{itemize}

\subsection{Stronger Single-Step Shifts and Edge Slicing}

Suppose a discrete or vanishing-margin method overcomes Theorem~\ref{thm:interior-barrier} on sparse layers, improving the square-root read-degree factor in Theorem~\ref{thm:single-step} to a smaller degree exponent $\beta$ below one-half. Formalizing that single-step guarantee as the \emph{Sparse Average Plank-Avoidance Hypothesis} (Definition~\ref{def:sapah} in Appendix~\ref{app:barrier-sapah}) directly links multi-layer parity wires to hypercube edge slicing.

\begin{theorem}[Consequences of Sharper Single-Step Plank Avoidance]\label{thm:sapah}
Suppose single-step sparse plank avoidance holds at exponent $\beta \in [0, 1/2)$ with polylogarithmic overhead $(\log n)^a$. Then:
\begin{enumerate}
  \item Every family of real hyperplanes slicing all edges of the $f$-dimensional boolean hypercube contains at least $\Omega\big(f^{\frac{1}{1+\beta}} / (\log f)^{\frac{a}{1+\beta}}\big)$ hyperplanes;
  \item Every depth-$d$ arbitrary-real-weight threshold circuit with skip connections computing $n$-bit parity requires wire count whose excess exponent decays at base $\lambda(\beta) = \frac{1 + \beta + \sqrt{(1+\beta)^2 + 4}}{2}$.
\end{enumerate}
\end{theorem}

The first implication follows by taking disjoint copies of a slicing family on blocks of inputs. For a block with exactly one surviving variable, at least one hyperplane must cut the remaining edge and hence stay active. The second implication follows from the degree recurrence. While the first implication no longer yields an improved slicing bound for fixed $\beta>0$ in view of~\cite{WZ26}, the slicing result itself does not establish the sparse plank-avoidance hypothesis. In particular, the open problem of approaching the golden-ratio decay base for wires remains.

\section{Related Work and Conclusion}\label{sec:conclusion}

\paragraph{Threshold circuit lower bounds, weights, and bootstrapping.}
Single threshold gates can require integer weights growing super-exponentially with fan-in, as shown by Muroga's upper bound and H{\aa}stad's matching lower bound~\cite{Muroga71,Hastad94}. Nevertheless, Goldmann, H{\aa}stad, and Razborov proved that polynomial-size depth-two majority circuits can simulate any real-weighted threshold gate~\cite{GHR92}. Classic constructions compute symmetric functions including parity in depth-bounded majority circuits with sublinear gate counts~\cite{SRK91,SRK94,BBL92}, while Paturi and Saks constructed Fibonacci-layered unit-weight parity circuits achieving golden-ratio wire decay~\cite{PS94}. For polynomially bounded weights at depth two, exponential lower bounds hold for Inner Product~\cite{HMPST93}, and rational approximation yields nearly quadratic parity wire bounds~\cite{PS94}. Under arbitrary real weights, Impagliazzo, Paturi, and Saks established base-$2.414$ wire bounds and root-depth gate bounds via monotone orientations~\cite{IPS97}. Subsequent work developed weighted noise-stability bounds~\cite{Peres04}, sparse depth-two satisfiability algorithms~\cite{IPS13}, super-linear gate and super-quadratic wire lower bounds at depths two and three~\cite{KW16,Che18}, and uniform-restriction average-case correlation bounds~\cite{CSS18}. Self-reducible bootstrapping and quantified derandomization further show how lowering the multi-layer wire decay base approaches separating constant-depth threshold circuits from logarithmic-depth circuits and nondeterministic exponential time~\cite{AK10,Tel18,CT19}.

\paragraph{Hypercube edge slicing and plank avoidance.}
Finding the minimum number of hyperplanes needed to slice every edge of the boolean hypercube is a foundational problem surveyed by Saks~\cite{Saks93}. Disjoint six-dimensional block slicings achieve five-sixths of the dimension, and recent computer-assisted ten-dimensional constructions lower the upper bound to four-fifths of the dimension~\cite{SIR26}. On the lower-bound side, O'Neil proved a square-root dimension bound~\cite{ONeil71}, and Paturi and Saks connected depth-two parity wires with skip connections to edge slicing via difference elimination~\cite{PS94}. Yehuda and Yehudayoff first broke the square-root barrier~\cite{YY21}, Klein reached exponent two-thirds via Euclidean fractional shifts~\cite{Klein23}, and Sauermann and Xu reached exponent $13/19$ via two-stage shifts~\cite{SX25}. More recently, Xie obtained an $n^{1-o(1)}$ lower bound~\cite{Xie26}, and Wang and Zhang proved $S(n)=\Omega(n/\log n)$~\cite{WZ26}. Classical plank theorems lower-bound convex-body coverage by central slabs~\cite{Bang51,Ball91}, while algorithmic discrepancy walks keep fractional points inside a convex intersection of slabs~\cite{Banaszczyk98,LM12,Rothvoss14,BDG18}. Multi-layer circuit elimination faces the opposite geometry of avoiding union-of-plank interiors across sparse mixed-scale layers without coordinate discarding, which \textsc{ScaleShift} accomplishes through dyadic infinity-norm decoupling.

\paragraph{Conclusion.}
The dyadic restriction yields decay base two for parity wire lower bounds. The new slicing result~\cite{WZ26} improves the depth-two termination of the restriction, giving $\Sigma_{d-1}=2^{d-1}-1$, stronger gate bounds, and improved formula--circuit separations. The underlying restriction remains unchanged. A sharper single-step bound would improve the decay base further, but Theorem~\ref{thm:interior-barrier} rules out such an improvement within the class of constant-margin interior product-rounding schemes. Discrete or vanishing-margin restrictions, correlated rounding, and restrictions adapted to bounded integer weights remain natural possibilities.

\paragraph{Acknowledgment.}
ChatGPT assisted with deriving the revised exponents from the new slicing bound and with editing the manuscript.

\clearpage
\appendix

\section{Preliminaries, Notation Ledger, and Concentration Tools}\label{app:prelim}

All logarithms $\log(\cdot)$ are to base $2$ unless written $\ln(\cdot)$ for base $e$. For $m \in \N$, $[m] := \{1, \dots, m\}$. For $u \in \R$ and $a > 0$, $\clip_a(u) := \max(-a, \min(a, u))$. We write $\widetilde{O}(f)$ and $\widetilde{\Omega}(f)$ to hide polylogarithmic factors in $n$ (factors of $(\log n)^{O(1)}$).

\subsection{Formal Circuit, Skip-Connection, and Formula Definitions}

A \emph{linear threshold gate} $g$ on inputs $x \in \{\pm 1\}^n$ is specified by real weights $w_g \in \R^n$ and a threshold $\theta_g \in \R$, computing $g(x) := \ind{\ip{w_g}{x} \ge \theta_g} \in \{0, 1\}$. Its \emph{support} is $\supp(g) := \{i \in [n] : w_{g, i} \neq 0\}$ and its \emph{fan-in} is $f_g := |\supp(g)|$.

A \emph{depth-$d$ threshold circuit} $\mathcal{C}$ on $\{\pm 1\}^n$ is a directed acyclic graph of maximum input-to-output path length $d$ with linear threshold gates. Any such DAG can be partitioned into layers $L_0, L_1, \dots, L_d$ (assigning each gate to the length of the longest path from $L_0$, with $L_0 = \{x_1, \dots, x_n\}$ and $|L_d| = 1$ the output gate), where \emph{skip connections} from $L_i$ to $L_j$ are permitted for all $0 \le i < j \le d$. The wire count $W(\mathcal{C})$ is always counted after merging parallel edges by summing their real weights and deleting any resulting zero-weight edge. A circuit has \emph{no direct $L_0 \to L_d$ wires} if no edge connects $L_0$ directly to $L_d$ (all other skip connections remain permitted). A \emph{depth-$d$ threshold formula} is a depth-$d$ threshold circuit (allowing skip connections from $L_0$) in which every internal gate has out-degree (fan-out) at most~$1$; its \emph{leaf size} $\mathsf{L}(\mathcal{C})$ (denoted $L$ in the main text) is the total number of wires leaving $L_0$.

We denote the number of wires entering the bottom gate layer $L_1$ by $W_{\mathrm{in}}(\mathcal{C}) := \sum_{g \in L_1} f_g$, the number of wires leaving $L_1$ by $W_{\mathrm{out}}(L_1) := \sum_{g \in L_1} \outdeg(g)$, and the set of skip wires leaving $L_0$ directly to $L_{\ge 2}$ by $\mathcal{W}_{\mathrm{skip}}$ (with count $|\mathcal{W}_{\mathrm{skip}}|$). The \emph{read-degree} of an input variable $i \in [n]$ in $L_1$ is $\deg_{L_1}(i) := |\{g \in L_1 : i \in \supp(g)\}|$. For a restriction $(S, z)$ with $S \subseteq [n]$, $\bar{S} := [n] \setminus S$, and $z \in \{\pm 1\}^{\bar{S}}$, write
\begin{align*}
\mathcal{G}_{\ge 1} &\;:=\; \{g \in L_1 : |\supp(g) \cap S| \ge 1\}, \qquad
\mathcal{G}_{=1} \;:=\; \{g \in L_1 : |\supp(g) \cap S| = 1\}, \\
\mathcal{G}_{\ge 2} &\;:=\; \{g \in L_1 : |\supp(g) \cap S| \ge 2\}.
\end{align*}
A gate $g \in L_1$ is \emph{active} under $(S, z)$ if $g\upharpoonright_{(S, z)}$ is non-constant on $\{\pm 1\}^{|S|}$. Writing $H_g(S) := \sum_{j \in \supp(g) \cap S} |w_{g, j}|$, a necessary condition for $g$ to be active is that $z$ lies in the \emph{active plank}
\[
P_g(S) \;:=\; \left\{z \in \{\pm 1\}^{\bar{S}} : \abs{\ip{w_{g, \bar{S}}}{z} - \theta_g} \le H_g(S)\right\}.
\]
Fixing $\bar{S}$ restricts $\pm \PARITY_n$ to $\pm \PARITY_{|S|}$, so every circuit computing $\PARITY_n$ reads all $n$ variables ($W(\mathcal{C}) \ge \mathsf{L}(\mathcal{C}) \ge n$), and no single linear threshold gate computes $\pm \PARITY_m$ for any $m \ge 2$. Table~\ref{tab:notation} summarizes all notation used across the appendices.

\begin{table}[!htbp]
\centering
\small
\begin{tabular}{@{}ll@{}}
\toprule
Symbol & Meaning \\
\midrule
$\mathcal{C}, \mathcal{C}^{(t)}$ & Threshold circuit or formula, and reduced circuit after $t$ steps \\
$W(\mathcal{C}), \mathsf{L}(\mathcal{C}), G$ & Total wire count ($W = n^{1+\Delta}$), formula leaf size ($L$), and total gate count \\
$W_{\mathrm{in}}, W_{\mathrm{out}}, \mathcal{W}_{\mathrm{skip}}$ & Bottom incoming/outgoing wires and $L_0 \to L_{\ge 2}$ skip-wire set \\
$\mathcal{G}_{\ge 1}, \mathcal{G}_{=1}, \mathcal{G}_{\ge 2}$ & Gates in $L_1$ with $|\supp(g)\cap S| \ge 1$, $= 1$, or $\ge 2$ \\
$m, m_t, n', \tilde{m}$ & Surviving variable counts before and after high-degree pruning \\
$D, D_t, G_t, \Phi$ & Max $L_1$-read-degree, layer-$t$ gate count, and internal fan-out bound \\
$B_{g,\ell}, B^{(u)}, r_g$ & Dyadic weight buckets of gate $g$, ordered full-input buckets, and bucket count \\
$u^\star(S)$ & Index of the bucket with the largest surviving weight \\
$s_{\mathrm{gap}}, T_0, \kappa$ & Prefix scale-gap parameter, shallow cutoff, and greedy prefix chain length \\
$X, \pi_X, z$ & Fractional shift vector, product rounding distribution, and rounded vector \\
$C_{\mathrm{ss}}, C_{\mathrm{step}}, C_{\mathrm{sap}}, C_{\mathrm{inc}}$ & Constants in Thm.~\ref{thm:single-step}, Lem.~\ref{lem:step}, $\SAPAH$, and Thm.~\ref{thm:incoherent} \\
$\Sigma^\star_{d-1}, \Sigma_{d-1}(\beta), \lambda(\beta)$ & Exponent sums ($\Sigma_{d-1}$ in Eq.~\eqref{eq:main-wire}) and decay base $\frac{1+\beta+\sqrt{(1+\beta)^2+4}}{2}$ \\
$\gamma, v_\gamma, \mathcal{K}_b, N_{\mathrm{blk}}$ & Margin, $v_\gamma = \gamma(2-\gamma)$, disjoint $D\times D$ blocks, and block count \\
$\omega, \omega_0, \psi_j(\omega), \epsilon(\omega)$ & Fourier frequency, cutoff, characteristic function, and log-remainder \\
\bottomrule
\end{tabular}
\caption{Complete notation reference ledger for the technical proofs.}
\label{tab:notation}
\end{table}

\subsection{Probabilistic and Matrix Concentration Inequalities}

\begin{lemma}[Chernoff Bounds]\label{lem:chernoff}
Let $Y = \sum_{i=1}^k Y_i$ be a sum of independent $\{0, 1\}$-valued random variables with $\mu := \E[Y]$.
\begin{enumerate}
\item For any $\varepsilon \in (0, 1)$, $\Pr[Y \le (1 - \varepsilon)\mu] \le \exp(-\varepsilon^2 \mu / 2)$.
\item For any $y > 0$, $\Pr[Y \ge 10\mu + y] \le 2^{-y}$. In particular, for any $n' \ge 2$, $\Pr[Y \ge 10\mu + 60 \ln n'] \le (n')^{-20}$.
\end{enumerate}
\end{lemma}

\begin{proof}
Part (1) is the standard lower-tail Chernoff bound. For part (2), if $\mu = 0$ then $Y = 0$ almost surely and the bound is immediate; assuming $\mu > 0$, the standard upper-tail bound gives $\Pr[Y \ge (1 + \delta)\mu] \le \big(\frac{e^\delta}{(1+\delta)^{1+\delta}}\big)^\mu \le \big(\frac{e}{1+\delta}\big)^{(1+\delta)\mu}$ for all $\delta > 0$. Setting $1 + \delta = 10 + y/\mu \ge 10$ gives $\frac{e}{1+\delta} \le \frac{e}{10} < \frac{1}{2}$ and $(1+\delta)\mu = 10\mu + y \ge y$, so $\Pr[Y \ge 10\mu + y] \le 2^{-y}$. Substituting $y = 60 \ln n'$ yields $2^{-60 \ln n'} = (n')^{-60 \ln 2} \le (n')^{-20}$.
\end{proof}

\begin{lemma}[Hoeffding's Inequality~\cite{Hoeffding63}]\label{lem:hoeffding}
Let $U_1, \dots, U_k$ be independent random variables with $U_i \in [a_i, b_i]$ almost surely. Then for all $y > 0$,
\[
\Pr\!\left[\abs{\sum_{i=1}^k (U_i - \E[U_i])} \ge y\right] \;\le\; 2 \exp\!\left(-\frac{2 y^2}{\sum_{i=1}^k (b_i - a_i)^2}\right).
\]
\end{lemma}

\begin{lemma}[Berry--Esseen Theorem~\cite{Berry41,Esseen45,She10}]\label{lem:berry-esseen}
Let $U_1, \dots, U_k$ be independent mean-zero random variables with $\sigma^2 := \sum_{i=1}^k \E[U_i^2] > 0$ and $\rho := \sum_{i=1}^k \E[|U_i|^3] < \infty$. Then for every $a < b$,
\[
\Pr\!\left[a \le \sum_{i=1}^k U_i \le b\right] \;\le\; \frac{b - a}{\sqrt{2\pi}\,\sigma} + \frac{2 \rho}{\sigma^3}.
\]
\end{lemma}

\begin{proof}
For independent non-identically distributed summands, Shevtsova~\cite{She10} established the Berry--Esseen constant $C_0 \le 0.5600 < 1$, so the CDF error at each endpoint $a, b$ is at most $C_0 \rho / \sigma^3 < \rho / \sigma^3$, and the standard normal density is at most $(2\pi)^{-1/2}$.
\end{proof}

\begin{lemma}[Matrix Bernstein Inequality~\cite{Tropp12}]\label{lem:matrix-bernstein}
Let $Z_1, \dots, Z_N \in \R^{M \times M}$ be independent symmetric random matrices satisfying $\E[Z_j] = 0$ and $\|Z_j\|_{\mathrm{op}} \le R$ almost surely for all $j \in [N]$. Set $v := \norm{\sum_{j=1}^N \E[Z_j^2]}_{\mathrm{op}}$. Then for all $u > 0$,
\[
\Pr\!\left[\norm{\sum_{j=1}^N Z_j}_{\mathrm{op}} \ge u\right] \;\le\; 2 M \exp\!\left(-\frac{u^2 / 2}{v + R u / 3}\right).
\]
\end{lemma}

\section{Proofs for the ScaleShift Single-Step Restriction}\label{app:single-step}

\subsection{Formal Definition of the Multiscale Bucketed Distribution \texorpdfstring{$\mathcal{D}_{\mathrm{MB}}(L_1, S)$}{D-MB(L1, S)}}

Let $L_1$ be a layer of linear threshold gates with arbitrary real weights on $n' \ge 2$ variables $\{\pm 1\}^{n'}$, where every variable has read-degree at most $D \ge 1$ in $L_1$. Given a surviving subset $S \subseteq [n']$, let $\bar{S} := [n'] \setminus S$ and $N_{\bar{S}} := |\bar{S}|$.

For each gate $g \in \mathcal{G}_{\ge 1}$ with weights $w_{g, j} \in \R \setminus \{0\}$ ($j \in \supp(g)$), partition its fixed support $\supp(g) \cap \bar{S}$ into pairwise disjoint dyadic weight buckets:
\[
B_{g, \ell} \;:=\; \left\{j \in \supp(g) \cap \bar{S} : 2^\ell \le \abs{w_{g, j}} < 2^{\ell+1}\right\}, \qquad \ell \in \Z.
\]
For each non-empty bucket $(g, \ell)$, define the $\ell_\infty$-normalized vector $\tilde{v}_{g, \ell} \in (-1, 1)^{\bar{S}}$ (written $v_{g,\ell}$ in~\eqref{eq:shift}) by
\[
(\tilde{v}_{g, \ell})_j \;:=\; \begin{cases}
\dfrac{w_{g, j}}{2^{\ell+1}} \in \big(-1, -\frac{1}{2}\big] \cup \big[\frac{1}{2}, 1\big), & j \in B_{g, \ell}, \\[6pt]
0, & j \notin B_{g, \ell}.
\end{cases}
\]
Draw independent uniform random variables $\alpha_{g, \ell} \stackrel{\mathrm{i.i.d.}}{\sim} U[-1, 1]$ for all pairs $(g, \ell)$ with $g \in \mathcal{G}_{\ge 1}$ and $B_{g, \ell} \neq \emptyset$. Set the deterministic step size $\eta := \frac{1}{20 \sqrt{D \ln n'}}$ and define the linear fractional shift vector
\[
X \;:=\; \eta \sum_{g \in \mathcal{G}_{\ge 1}} \sum_{\ell : B_{g, \ell} \neq \emptyset} \alpha_{g, \ell} \, \tilde{v}_{g, \ell} \;\in\; \R^{\bar{S}}.
\]
Let $\bar{X} \in [-1/2, 1/2]^{\bar{S}}$ be the coordinate-wise truncation $\bar{X}_j := \clip_{1/2}(X_j)$. Conditioned on $X$, sample $z \in \{\pm 1\}^{\bar{S}}$ with mutually independent coordinates such that $\E[z_j \mid X] = \bar{X}_j$ (written $z \sim \pi_{\bar{X}}$). Denote this joint distribution of $(\alpha, z)$ by $\mathcal{D}_{\mathrm{MB}}(L_1, S)$, and define the box event $\mathcal{E}_{\mathrm{box}} := \{X \in [-1/2, 1/2]^{\bar{S}}\}$.

\subsection{Core Lemmas and Proof of Theorem~\ref{thm:single-step}}

\begin{lemma}[Box Feasibility]\label{lem:box}
For every $S \subseteq [n']$ ($n' \ge 2$) and every real-weighted layer $L_1$ of maximum variable read-degree at most $D \ge 1$,
\[
\Pr_\alpha[\neg \mathcal{E}_{\mathrm{box}}] \;=\; \Pr_\alpha\!\left[\exists j \in \bar{S},\; \abs{X_j} > \frac{1}{2}\right] \;\le\; 2 (n')^{-49}.
\]
\end{lemma}

\begin{proof}
Fix any coordinate $j \in \bar{S}$. For each gate $g \in \mathcal{G}_{\ge 1}$, the buckets $\{B_{g, \ell}\}_\ell$ are pairwise disjoint, so $j$ belongs to at most one bucket of $g$. Since $j$ has read-degree at most $D$ in $L_1$, the sum $X_j = \sum_{g, \ell} \eta \alpha_{g, \ell} (\tilde{v}_{g, \ell})_j$ has at most $D$ non-zero terms. Each non-zero term is independent, has mean $0$, and lies in $[-\eta, \eta]$ because $|(\tilde{v}_{g, \ell})_j| < 1$. By Hoeffding's inequality (Lemma~\ref{lem:hoeffding}),
\[
\Pr_\alpha\!\left[\abs{X_j} > \frac{1}{2}\right] \;\le\; 2 \exp\!\left(-\frac{2 (1/2)^2}{D (2\eta)^2}\right) \;=\; 2 \exp\!\left(-\frac{1}{8 D \eta^2}\right) \;=\; 2 \exp(-50 \ln n') \;=\; 2 (n')^{-50}.
\]
Taking a union bound over all $N_{\bar{S}} = |\bar{S}| \le n'$ coordinates gives $\Pr_\alpha[\neg \mathcal{E}_{\mathrm{box}}] \le 2 N_{\bar{S}} (n')^{-50} \le 2 (n')^{-49}$.
\end{proof}

\begin{lemma}[Single-Bucket Conditional Decoupling: Bound A]\label{lem:single-bucket}
Fix $S \subseteq [n']$ ($n' \ge 2$) and any gate $g \in \mathcal{G}_{\ge 1}$. Let $B_{g, \ell}$ be any non-empty fixed bucket of $g$ with size $k := |B_{g, \ell}| \ge 1$, and let $\tilde{h} := H_g(S) / 2^{\ell+1} > 0$. There exists an absolute constant $C_{\mathrm{A}} > 0$ such that
\[
\Pr_{\alpha, z}\!\left[z \in P_g(S) \wedge \mathcal{E}_{\mathrm{box}} \;\middle|\; S\right] \;\le\; C_{\mathrm{A}} \min\!\left\{1,\; \frac{1+\tilde{h}}{\sqrt{k}},\; \sqrt{D}\ln n' \cdot \left(\frac{\tilde{h}}{k} + \frac{1}{\sqrt{k}}\right) \min\!\left(1,\; \frac{1+\tilde{h}}{\sqrt{k}}\right)\right\} + 2(n')^{-50}.
\]
\end{lemma}

\begin{proof}
Set $A := B_{g, \ell}$ and $R := (\supp(g) \cap \bar{S}) \setminus A$. Let $\alpha_{-(g, \ell)}$ denote all shift variables other than $\alpha_{g, \ell}$. Because $\supp(\tilde{v}_{g, \ell}) = A$ is disjoint from $R$, the vector $X|_R$ depends only on $\alpha_{-(g, \ell)}$ and is independent of $\alpha_{g, \ell}$. Since $z \sim \pi_{\bar{X}}$ samples coordinates independently given $X$, the pair $(\alpha_{-(g, \ell)}, z|_R)$ is independent of $\alpha_{g, \ell}$.

Define the residual threshold $\theta_{\mathrm{res}} := \theta_g - \ip{w_{g, R}}{z|_R}$, which is a deterministic function of $z|_R$. On $A$, every coordinate satisfies $w_{g, j} / 2^{\ell+1} = (\tilde{v}_{g, \ell})_j \in (-1, -1/2] \cup [1/2, 1)$, so
\[
\frac{\ip{w_{g, A}}{X|_A}}{2^{\ell+1}} \;=\; \ip{\tilde{v}_{g, \ell}}{X|_A} \;=\; \eta \norm{\tilde{v}_{g, \ell}}_2^2 \cdot \alpha_{g, \ell} + C_{g, \ell}(\alpha_{-(g, \ell)}),
\]
where the slope satisfies $\eta \norm{\tilde{v}_{g, \ell}}_2^2 \ge \frac{1}{4}\eta k$. Define the event (a function of $\alpha$ and $z|_R$):
\[
\mathcal{B} \;:=\; \left\{\abs{\ip{\tilde{v}_{g, \ell}}{X|_A} - \frac{\theta_{\mathrm{res}}}{2^{\ell+1}}} \;\le\; \tilde{h} + 10\sqrt{k \ln n'}\right\}.
\]
We decompose the target probability as
\begin{equation}\label{eq:box-split}
\Pr_{\alpha, z}\!\left[z \in P_g(S) \wedge \mathcal{E}_{\mathrm{box}} \;\middle|\; S\right] \;=\; \Pr_{\alpha, z}\!\left[\mathcal{B} \wedge z \in P_g(S) \wedge \mathcal{E}_{\mathrm{box}} \;\middle|\; S\right] + \Pr_{\alpha, z}\!\left[\neg \mathcal{B} \wedge z \in P_g(S) \wedge \mathcal{E}_{\mathrm{box}} \;\middle|\; S\right].
\end{equation}

\paragraph{Second term of~\eqref{eq:box-split}.}
Condition on any outcome of $(\alpha, z|_R)$ satisfying $\neg \mathcal{B} \wedge \mathcal{E}_{\mathrm{box}}$. Under $\mathcal{E}_{\mathrm{box}}$, we have $\bar{X}|_A = X|_A$, so the coordinates $\{z_j\}_{j \in A}$ are independent with $\E[z_j \mid \alpha, z|_R] = X_j$. The event $z \in P_g(S)$ is equivalent to $|\ip{\tilde{v}_{g, \ell}}{z|_A} - \theta_{\mathrm{res}}/2^{\ell+1}| \le \tilde{h}$, which under $\neg \mathcal{B}$ implies $|\ip{\tilde{v}_{g, \ell}}{z|_A - X|_A}| > 10\sqrt{k \ln n'}$. Each term $(\tilde{v}_{g, \ell})_j (z_j - X_j)$ is independent with mean $0$ and range length at most $2|(\tilde{v}_{g, \ell})_j| < 2$. By Hoeffding's inequality (Lemma~\ref{lem:hoeffding}),
\[
\Pr_{z|_A}\!\left[z \in P_g(S) \;\middle|\; \alpha, z|_R\right] \;\le\; 2 \exp\!\left(-\frac{2 \cdot 100 k \ln n'}{4 k}\right) \;=\; 2 (n')^{-50}.
\]
Averaging over $(\alpha, z|_R)$ bounds the second term of~\eqref{eq:box-split} by $2(n')^{-50}$.

\paragraph{First term of~\eqref{eq:box-split}.}
Condition on any outcome of $(\alpha, z|_R)$ satisfying $\mathcal{B} \wedge \mathcal{E}_{\mathrm{box}}$. Again $\bar{X}|_A = X|_A$, and for each $j \in A$ the variable $Y_j := (\tilde{v}_{g, \ell})_j (z_j - X_j)$ is independent with $\E[Y_j] = 0$. Since $|X_j| \le 1/2$ and $|(\tilde{v}_{g, \ell})_j| \in [1/2, 1)$, we have $\Var(z_j) = 1 - X_j^2 \in [3/4, 1]$, so
\[
\sigma_A^2 \;:=\; \sum_{j \in A} \Var(Y_j) \;\in\; \left[\frac{3}{16} k,\; k\right], \qquad \rho_A \;:=\; \sum_{j \in A} \E\!\left[\abs{Y_j}^3\right] \;\le\; 8 k.
\]
By the Berry--Esseen theorem (Lemma~\ref{lem:berry-esseen}), the probability that $\sum_{j \in A} Y_j$ falls in the interval of half-width $\tilde{h}$ centered at $\theta_{\mathrm{res}}/2^{\ell+1} - \ip{\tilde{v}_{g, \ell}}{X|_A}$ is at most
\[
\Pr_{z|_A}\!\left[z \in P_g(S) \;\middle|\; \alpha, z|_R\right] \;\le\; \min\!\left(1,\; \frac{2\tilde{h}}{\sqrt{2\pi}\,\sigma_A} + \frac{16 k}{\sigma_A^3}\right) \;\le\; C_1 \min\!\left(1,\; \frac{1 + \tilde{h}}{\sqrt{k}}\right)
\]
for an absolute constant $C_1 \ge 1$. Averaging over $(\alpha, z|_R)$ gives the bound $C_1 \min(1, (1+\tilde{h})/\sqrt{k})$ for the first term of~\eqref{eq:box-split}.

To obtain the product bound without coupling $\alpha_{g, \ell}$ and $\mathcal{E}_{\mathrm{box}}$, average over $(\alpha, z|_R)$ and apply $\ind{\mathcal{B} \wedge \mathcal{E}_{\mathrm{box}}} \le \ind{\mathcal{B}}$:
\[
\Pr_{\alpha, z}\!\left[\mathcal{B} \wedge z \in P_g(S) \wedge \mathcal{E}_{\mathrm{box}} \;\middle|\; S\right] \;\le\; C_1 \min\!\left(1,\; \frac{1+\tilde{h}}{\sqrt{k}}\right) \cdot \E_{\alpha_{-(g, \ell)}, z|_R}\!\left[\Pr_{\alpha_{g, \ell}}\!\left[\mathcal{B} \;\middle|\; \alpha_{-(g, \ell)}, z|_R\right]\right].
\]
Because $\alpha_{g, \ell} \sim U[-1, 1]$ is independent of $(\alpha_{-(g, \ell)}, z|_R)$, conditioned on $(\alpha_{-(g, \ell)}, z|_R)$ the quantity $\ip{\tilde{v}_{g, \ell}}{X|_A}$ is uniformly distributed on an interval of length $2 \eta \norm{\tilde{v}_{g, \ell}}_2^2 \ge \frac{1}{2}\eta k$. Hence
\[
\Pr_{\alpha_{g, \ell}}\!\left[\mathcal{B} \;\middle|\; \alpha_{-(g, \ell)}, z|_R\right] \;\le\; \min\!\left(1,\; \frac{2(\tilde{h} + 10\sqrt{k \ln n'})}{\frac{1}{2}\eta k}\right) \;\le\; 80 \sqrt{D \ln n'} \left(\frac{\tilde{h}}{k} + \frac{10\sqrt{\ln n'}}{\sqrt{k}}\right).
\]
Since $\ln n' \ge \ln 2 > 0.6$, setting $C_{\mathrm{A}} := 800 C_1$ yields the stated bound.
\end{proof}

\begin{lemma}[Prefix Scale-Chain Anti-Concentration: Bound B]\label{lem:prefix}
Fix any gate $g \in L_1$ and partition its entire input support $\supp(g)$ (before sampling $S$) into $r_g$ non-empty dyadic buckets $B^{(1)}, \dots, B^{(r_g)}$ ordered from heaviest to lightest scale, corresponding to strictly decreasing integers $\ell_1 > \ell_2 > \dots > \ell_{r_g}$ where $B^{(u)} = \{j \in \supp(g) : 2^{\ell_u} \le |w_{g, j}| < 2^{\ell_u + 1}\}$. Given $S \subseteq [n']$ with $|\supp(g) \cap S| \ge 1$, let $u^\star = u^\star(S) \in [r_g]$ be the smallest index maximizing $H_g^{(u)} := \sum_{j \in B^{(u)} \cap S} |w_{g, j}|$. Then:
\begin{enumerate}
\item $H_g(S) = \sum_{u=1}^{r_g} H_g^{(u)} \le (2 \log n' + 3) H_g^{(u^\star)} \le (4 \log n' + 6) |B^{(u^\star)} \cap S| \cdot 2^{\ell_{u^\star}}$.
\item Let $s_{\mathrm{gap}} := \lceil \log(16 n' \log(4n')) \rceil$ and $T_0 := 100 (\log n') \cdot s_{\mathrm{gap}}$. If $n' \ge 16$ and $u^\star(S) > T_0$, then for every $\alpha$ satisfying $\mathcal{E}_{\mathrm{box}}$,
\[
\Pr_{z \sim \pi_X}\!\left[z \in P_g(S) \;\middle|\; S, \alpha\right] \;\le\; (n')^{-30}.
\]
\end{enumerate}
\end{lemma}

\begin{proof}
For part (1), let $M_{\max} := H_g^{(u^\star)}$. Every bucket $u$ with $2^{\ell_u + 1} \le M_{\max} / (n')^2$ has all weights at most $M_{\max} / (n')^2$; summing over at most $n'$ such coordinates gives total contribution at most $M_{\max} / n' \le M_{\max}$. Any remaining bucket $u$ with $H_g^{(u)} > 0$ satisfies $M_{\max} / (2(n')^2) < 2^{\ell_u} \le M_{\max}$. The number of integers $\ell_u$ in this range is at most $\lfloor \log(2(n')^2) \rfloor + 1 \le 2\log n' + 2$, and each contributes at most $M_{\max}$. Summing gives $H_g(S) \le (2\log n' + 3) M_{\max}$. Since each weight in $B^{(u^\star)}$ is less than $2^{\ell_{u^\star} + 1}$, we have $M_{\max} \le 2 |B^{(u^\star)} \cap S| \cdot 2^{\ell_{u^\star}}$, proving (1).

For part (2), suppose $n' \ge 16$ and $u^\star := u^\star(S) > T_0$. Construct a greedy subsequence $1 = u_1 < u_2 < \dots < u_\kappa < u^\star$ by setting $u_{j+1} := \min\{u > u_j : \ell_u \le \ell_{u_j} - s_{\mathrm{gap}}\}$ and stopping at the largest $u_\kappa$ satisfying $\ell_{u_\kappa} \ge \ell_{u^\star} + s_{\mathrm{gap}}$. Because $\ell_1 > \ell_2 > \dots > \ell_{u^\star}$ are strictly decreasing integers, every step satisfies $u_{j+1} \le u_j + s_{\mathrm{gap}}$ (so $u_\kappa \le 1 + (\kappa - 1) s_{\mathrm{gap}}$), and every index $u \le u^\star - s_{\mathrm{gap}}$ satisfies $\ell_u \ge \ell_{u^\star} + s_{\mathrm{gap}}$. At termination, the next candidate index exceeds $u^\star - s_{\mathrm{gap}}$, so $u_\kappa + s_{\mathrm{gap}} \ge u^\star - s_{\mathrm{gap}} + 1$, whence $1 + (\kappa - 1) s_{\mathrm{gap}} \ge u^\star - 2 s_{\mathrm{gap}} + 1$, i.e., $(\kappa + 1) s_{\mathrm{gap}} \ge u^\star$. Therefore
\[
\kappa \;\ge\; \left\lfloor \frac{u^\star}{s_{\mathrm{gap}}} \right\rfloor - 2 \;>\; 100 \log n' - 3 \;\ge\; 90 \log n'
\]
(using $u^\star / s_{\mathrm{gap}} > 100 \log n'$ and $10 \log n' \ge 40 > 3$ for $n' \ge 16$). For every $j \in [\kappa]$, we have $\ell_{u_j} \ge \ell_{u^\star} + s_{\mathrm{gap}}$, hence $2^{\ell_{u_j}} \ge 16 n' \log(4n') \cdot 2^{\ell_{u^\star}} > 2 n' \cdot 2^{\ell_{u^\star}} \ge H_g^{(u^\star)}$. If $B^{(u_j)} \cap S$ were non-empty, then $H_g^{(u_j)} \ge 2^{\ell_{u_j}} > H_g^{(u^\star)}$, contradicting the maximality of $u^\star$. Thus $B^{(u_j)} \subseteq \bar{S}$ is non-empty for every $j \in [\kappa]$.

Pick one representative coordinate $i_j \in B^{(u_j)}$ for each $j \in [\kappa]$, set $I := \{i_1, \dots, i_\kappa\}$, and condition on $z|_{\bar{S} \setminus I}$. For each $j \in [\kappa]$, using $\ell_{u_{j+1}} \le \ell_{u_j} - s_{\mathrm{gap}}$ (with the convention $\sum_{s=\kappa+1}^\kappa = 0$) and part (1) with $|B^{(u^\star)} \cap S| \le n'$,
\begin{align*}
\sum_{s = j+1}^\kappa \abs{w_{g, i_s}} + H_g(S)
&\;\le\; n' \cdot 2^{\ell_{u_{j+1}} + 1} + (4\log n' + 6) n' \cdot 2^{\ell_{u^\star}} \\
&\;\le\; \frac{2 + 4\log n' + 6}{16 \log(4n')} \cdot 2^{\ell_{u_j}}
\;=\; \frac{1}{4} \cdot 2^{\ell_{u_j}} \;<\; \frac{1}{2} \abs{w_{g, i_j}}.
\end{align*}
Reveal $z_{i_1}, \dots, z_{i_\kappa}$ sequentially. Conditioned on $z_{i_1}, \dots, z_{i_{j-1}}$ and $z|_{\bar{S} \setminus I}$, flipping $z_{i_j} \in \{\pm 1\}$ shifts $\ip{w_{g, \bar{S}}}{z}$ by $2|w_{g, i_j}|$, whereas the remaining swing plus $H_g(S)$ is less than $\frac{1}{2}|w_{g, i_j}|$. Hence at most one choice $z_{i_j} \in \{\pm 1\}$ is compatible with $z \in P_g(S)$. Under $\mathcal{E}_{\mathrm{box}}$, $|X_{i_j}| \le 1/2$ gives $\Pr[z_{i_j} = s \mid X] = \frac{1 + s X_{i_j}}{2} \le \frac{3}{4}$ for each $s \in \{\pm 1\}$. By independence of the coordinates of $z$ given $X$,
\[
\Pr_{z \sim \pi_X}\!\left[z \in P_g(S) \;\middle|\; S, \alpha\right] \;\le\; \left(\frac{3}{4}\right)^\kappa \;\le\; \left(\frac{3}{4}\right)^{90 \log n'} \;<\; (n')^{-30}. \qedhere
\]
\end{proof}

\begin{proof}[Proof of Theorem~\ref{thm:single-step}]
Write $n'$ for the layer variable count ($n' \ge 16$) and $q_1 := q \in ((n')^{-1}, \frac{1}{80\ln n'}]$. Fix a gate $g \in L_1$ of fan-in $f := f_g \ge 2$, and let $B^{(1)}, \dots, B^{(r_g)}$ be its full-input dyadic buckets as in Lemma~\ref{lem:prefix}, with sizes $k_u := |B^{(u)}|$ ($\sum_{u=1}^{r_g} k_u = f$). By Lemma~\ref{lem:box}, $\Pr[\neg \mathcal{E}_{\mathrm{box}}] \le 2(n')^{-49}$, and by Lemma~\ref{lem:prefix}(2), $\Pr[u^\star(S) > T_0 \wedge z \in P_g(S) \wedge \mathcal{E}_{\mathrm{box}}] \le (n')^{-30}$. In part (1), these two events contribute at most $O((n')^{-30}) \ll \sqrt{D} q_1$; in part (2), multiplying by $|\supp(g) \cap S| \le n'$ gives at most $O((n')^{-29}) \ll f \sqrt{D} q_1^2$ (since $q_1 > (n')^{-1}$ and $n' \ge 16$). It therefore suffices to bound
\begin{align*}
\mathcal{A}_u &\;:=\; \left\{u^\star(S) = u \wedge z \in P_g(S) \wedge \mathcal{E}_{\mathrm{box}}\right\}, \\
\Pr[\mathcal{A}_u] &\;=\; \E_S\!\left[\ind{u^\star(S) = u} \cdot \Pr_{\alpha, z}\!\left[z \in P_g(S) \wedge \mathcal{E}_{\mathrm{box}} \;\middle|\; S\right]\right],
\end{align*}
for each $u \in \{1, \dots, \min(r_g, T_0)\}$, where $T_0 = O(\log^2 n')$.

For fixed $u \le T_0$, let $s_u := |B^{(u)} \cap S| \sim \mathrm{Bin}(k_u, q_1)$ and $k_u' := |B^{(u)} \setminus S| = k_u - s_u$. On the event $\{u^\star(S) = u\}$, we have $s_u \ge 1$ and, by Lemma~\ref{lem:prefix}(1), the normalized plank half-width for $B^{(u)} \setminus S$ satisfies $\tilde{h}_u = H_g(S) / 2^{\ell_u + 1} \le (2\log n' + 3)\, s_u$. We record two uniform tail bounds valid for $q_1 \le \frac{1}{80 \ln n'} \le \frac{1}{8}$:
\begin{itemize}
\item Whenever $k_u > 80 \ln n'$, $\Pr[s_u > k_u / 2] \le q_1^{k_u / 2} \sum_{j=0}^{k_u} \binom{k_u}{j} = 2^{k_u} q_1^{k_u / 2} \le 2^{-k_u / 2} \le (n')^{-20}$, so $k_u' \ge k_u / 2$ holds with probability at least $1 - (n')^{-20}$.
\item By Lemma~\ref{lem:chernoff}(2), for every $k_u \ge 1$, $\Pr[s_u > 10 k_u q_1 + 60 \ln n'] \le (n')^{-20}$.
\end{itemize}

\paragraph{Part (1): Single-gate survival probability.}
If $\sqrt{D} q_1 \ge 1$, part (1) is trivial; assume $\sqrt{D} q_1 < 1$. Fix $u \le T_0$ and consider three regimes for $k_u$:

\emph{Case 1a: $k_u \le \max(D, 80 \ln n')$.}
If $k_u \le 80 \ln n'$, then $\Pr[\mathcal{A}_u] \le \Pr[s_u \ge 1] \le k_u q_1 \le 80 (\ln n') q_1 = O(\log n') \sqrt{D} q_1$. Otherwise $80 \ln n' < k_u \le D$, so $k_u' \ge k_u / 2$ holds with probability at least $1 - (n')^{-20}$. On $\{u^\star(S) = u \wedge k_u' \ge k_u / 2\}$, the Berry--Esseen term of Lemma~\ref{lem:single-bucket} yields $\Pr[z \in P_g(S) \wedge \mathcal{E}_{\mathrm{box}} \mid S] \le O\big(\frac{s_u \log n'}{\sqrt{k_u}}\big) + 2(n')^{-50}$. Taking expectation over $S$ and relaxing $\ind{u^\star(S) = u} \le \ind{s_u \ge 1}$ gives
\[
\Pr[\mathcal{A}_u] \;\le\; O\!\left(\frac{\log n'}{\sqrt{k_u}}\right) \E[s_u] + 2(n')^{-20} \;=\; O(\log n' \cdot \sqrt{k_u} q_1) + 2(n')^{-20} \;=\; O(\log n' \cdot \sqrt{D} q_1).
\]

\emph{Case 1b: $\max(D, 80\ln n') < k_u \le 1/q_1$.}
Here $k_u' \ge k_u / 2$ holds with probability at least $1 - (n')^{-20}$. On $\{u^\star(S) = u \wedge k_u' \ge k_u / 2\}$ with $s_u = s \ge 1$, we have $\tilde{h}_u \le O(s \log n')$, so $\frac{\tilde{h}_u}{k_u'} + \frac{1}{\sqrt{k_u'}} \le O\big(\frac{s \log n'}{\sqrt{k_u}}\big)$. Applying the product bound of Lemma~\ref{lem:single-bucket} gives
\[
\ind{u^\star(S) = u}\Pr\!\left[z \in P_g(S) \wedge \mathcal{E}_{\mathrm{box}} \;\middle|\; S\right] \;\le\; O\!\left(\frac{\sqrt{D} (\log n')^3 \, s_u^2}{k_u}\right) + 2(n')^{-50}.
\]
Because $k_u q_1 \le 1$, we have $\E[s_u^2 \ind{s_u \ge 1}] = k_u q_1 + k_u(k_u - 1) q_1^2 \le 2 k_u q_1$. Taking expectation over $S$ cancels $k_u$:
\[
\Pr[\mathcal{A}_u] \;\le\; O\!\left(\frac{\sqrt{D} (\log n')^3}{k_u}\right) \cdot 2 k_u q_1 + 2(n')^{-20} \;=\; O\!\left((\log n')^3 \sqrt{D} q_1\right).
\]

\emph{Case 1c: $k_u > 1/q_1$.}
Since $q_1 \le \frac{1}{80 \ln n'}$, we have $k_u > 80 \ln n'$ and $k_u q_1 > 1$. With probability at least $1 - 2(n')^{-20}$, both $k_u' \ge k_u / 2$ and $s_u \le 10 k_u q_1 + 60 \ln n' \le 70 k_u q_1 \ln n'$ hold, giving $\tilde{h}_u \le O(k_u q_1 (\log n')^2)$ on $\{u^\star(S) = u\}$.
\begin{itemize}
\item If $1/q_1 < k_u \le 1/q_1^2$ (so $k_u q_1 \le \sqrt{k_u}$), then $\frac{\tilde{h}_u}{k_u'} + \frac{1}{\sqrt{k_u'}} \le O\big(\frac{(\log n')^2}{\sqrt{k_u}}\big)$ and $\frac{1+\tilde{h}_u}{\sqrt{k_u'}} \le O\big(\frac{k_u q_1 (\log n')^2}{\sqrt{k_u}}\big)$. Lemma~\ref{lem:single-bucket} yields $\Pr[\mathcal{A}_u] \le O\big((\log n')^5 \sqrt{D} q_1\big)$.
\item If $k_u > 1/q_1^2$, then $\min(1, \frac{1+\tilde{h}_u}{\sqrt{k_u'}}) \le 1$ and $\frac{\tilde{h}_u}{k_u'} + \frac{1}{\sqrt{k_u'}} \le O(q_1 (\log n')^2)$. Lemma~\ref{lem:single-bucket} yields $\Pr[\mathcal{A}_u] \le O\big((\log n')^3 \sqrt{D} q_1\big)$.
\end{itemize}
Summing over $u \le T_0 = O(\log^2 n')$ and adding the rare-event bounds yields $\Pr[|\supp(g) \cap S| \ge 1 \wedge z \in P_g(S)] \le C_{(1)} (\log n')^7 \sqrt{D} q_1$ for an absolute constant $C_{(1)} \ge 1$.

\paragraph{Part (2): Expected surviving wires in active multi-variable gates.}
Split into two cases according to $f = f_g$.

\emph{Case 2a: $f \ge 1/q_1$.}
By Lemma~\ref{lem:chernoff}(2), $|\supp(g) \cap S| \le 10 f q_1 + 60 \ln n' \le 70 f q_1 \ln n'$ holds with probability at least $1 - (n')^{-20}$. Combining this with part (1) gives
\begin{align*}
\E\!\left[|\supp(g) \cap S| \cdot \ind{|\supp(g) \cap S| \ge 2 \wedge z \in P_g(S)}\right]
&\;\le\; 70 f q_1 (\ln n')\, C_{(1)} (\log n')^7 \sqrt{D} q_1 + (n')^{-19} \\
&\;\le\; 71\, C_{(1)} (\log n')^8 f \sqrt{D} q_1^2,
\end{align*}
using $70\ln n' \le 70\log n'$ and $n'\cdot(n')^{-20} \le (\log n')^8 f\sqrt{D}q_1^2$ (since $q_1 > 1/n'$ and $f \ge 2$).

\emph{Case 2b: $f < 1/q_1$.}
By Lemma~\ref{lem:chernoff}(2), $|\supp(g) \cap S| \le 70 \ln n'$ holds with probability at least $1 - (n')^{-20}$. For each $u \le T_0$, we have $k_u \le f < 1/q_1$. Consider the second-moment weight of $s_u$ restricted to $\mathcal{M}_u := \{s_u \ge 1 \wedge |\supp(g) \cap S| \ge 2\}$:
\begin{itemize}
\item For $s_u \ge 2$, using $s^2 \le 2 s(s - 1)$, $\sum_{s=2}^{k_u} s^2 \Pr[s_u = s] \le 2 k_u (k_u - 1) q_1^2 \le 2 k_u f q_1^2$.
\item For $s_u = 1$, the event $|\supp(g) \cap S| \ge 2$ requires $|(\supp(g) \setminus B^{(u)}) \cap S| \ge 1$. Because $B^{(u)}$ and $\supp(g) \setminus B^{(u)}$ are disjoint, $\Pr[s_u = 1 \wedge |(\supp(g) \setminus B^{(u)}) \cap S| \ge 1] \le (k_u q_1)(f q_1) = k_u f q_1^2$.
\end{itemize}
Therefore both $\E[s_u \ind{\mathcal{M}_u}]$ and $\E[s_u^2 \ind{\mathcal{M}_u}]$ are at most $3 k_u f q_1^2$:
\begin{itemize}
\item If $k_u \le 80\ln n'$, then $\Pr[\mathcal{M}_u] \le 3 k_u f q_1^2 \le O(\log n') f \sqrt{D} q_1^2$.
\item If $80\ln n' < k_u \le D$, repeating Case~1a with $\E[s_u \ind{\mathcal{M}_u}]$ in place of $\E[s_u]$ gives $O(\log n' \cdot \sqrt{k_u} f q_1^2) + 2(n')^{-20} = O(\log n' \cdot f \sqrt{D} q_1^2)$.
\item If $\max(D, 80\ln n') < k_u \le f < 1/q_1$, repeating Case~1b with $\E[s_u^2 \ind{\mathcal{M}_u}]$ in place of $\E[s_u^2 \ind{s_u \ge 1}]$ gives $O((\log n')^3 f \sqrt{D} q_1^2) + 2(n')^{-20} = O((\log n')^3 f \sqrt{D} q_1^2)$.
\end{itemize}
Multiplying by $|\supp(g) \cap S| \le 70 \ln n'$, adding $n' (n')^{-20}$ for the upper-tail event, and summing over $u \le T_0 = O(\log^2 n')$ gives $O((\log n')^6 f \sqrt{D} q_1^2) \le 71\,C_{(1)}(\log n')^8 f\sqrt{D}q_1^2$ after enlarging $C_{(1)}$ if necessary. Setting $C := C_{\mathrm{ss}} := 71\, C_{(1)}$ proves both parts.
\end{proof}

\section{Multi-Step Elimination, Wire Bounds, and Constant Tracking}\label{app:wires}

\begin{lemma}[Depth-$2$ Skip-Wire Elimination~{\cite[Lemma~1]{PS94}}]\label{lem:ps94-skip}
Let $S(k)$ denote the minimum number of real hyperplanes slicing every edge of $\{\pm 1\}^k$. For every $m \ge 3$ and every depth-$2$ arbitrary-real-weight threshold circuit $\mathcal{C}$ (allowing arbitrary $L_0 \to L_2$ skip connections) computing $\pm \PARITY_m$ on $\{\pm 1\}^m$, every input variable $i \in [m]$ has bottom-layer read-degree $\deg_{L_1}(i) \ge \frac{1}{2} S(m - 1)$, and hence $W_{\mathrm{in}}(\mathcal{C}) \ge \frac{m}{2} S(m - 1)$.
\end{lemma}

\begin{proof}
Write the output gate as $\ind{L(x) \ge \theta_0}$ with $L(x) = \sum_{j=1}^m \beta_j x_j + \sum_{g \in L_1} \gamma_g g(x)$ and $g(x) = \ind{\ip{w_g}{x} \ge \theta_g}$. Perturbing $\theta_0$ and each $\theta_g$ slightly downward preserves all gate values on the finite set $\{\pm 1\}^m$ while ensuring $L(x) \neq \theta_0$ and $\ip{w_g}{x} \neq \theta_g$ for all $x \in \{\pm 1\}^m$ and $g \in L_1$. Fix $i \in [m]$, write $x = (y, x_i)$ with $y \in \{\pm 1\}^{[m]\setminus\{i\}}$ and $x_i \in \{\pm 1\}$, and set $L_{1, i} := \{g \in L_1 : i \in \supp(g)\}$. Since $(y, +1)$ and $(y, -1)$ have opposite parities, $L(y, +1) - \theta_0$ and $L(y, -1) - \theta_0$ have opposite strict signs, so the difference
\[
\Delta_i(y) \;:=\; L(y, +1) - L(y, -1) \;=\; 2\beta_i + \sum_{g \in L_{1, i}} \gamma_g \big(g(y, +1) - g(y, -1)\big)
\]
is non-zero and changes strict sign across every edge $(y, y')$ of $\{\pm 1\}^{m-1}$ (all skip wires $\beta_j y_j$ for $j \neq i$ and all gates $g \notin L_{1, i}$ cancel). For each $g \in L_{1, i}$, define two parallel hyperplanes $H_g^\pm := \{y \in \R^{m-1} : \ip{w_{g, -i}}{y} = \theta_g \mp w_{g, i}\}$, neither passing through any vertex of $\{\pm 1\}^{m-1}$. If an edge $(y, y')$ of $\{\pm 1\}^{m-1}$ were sliced by neither $H_g^+$ nor $H_g^-$ for any $g \in L_{1, i}$, then $g(y, +1) = g(y', +1)$ and $g(y, -1) = g(y', -1)$ for all $g \in L_{1, i}$, giving $\Delta_i(y) = \Delta_i(y')$, impossible since $\Delta_i(y)\Delta_i(y') < 0$. Thus the $2|L_{1, i}|$ hyperplanes $\{H_g^+, H_g^- : g \in L_{1, i}\}$ slice every edge of $\{\pm 1\}^{m-1}$, so $\deg_{L_1}(i) = |L_{1, i}| \ge \frac{1}{2} S(m - 1)$; summing over $i \in [m]$ gives $W_{\mathrm{in}}(\mathcal{C}) \ge \frac{m}{2} S(m - 1)$.
\end{proof}

\begin{lemma}[Deterministic Single-Step Layer Elimination]\label{lem:step}
Let $\beta \in [0, 1/2]$, and suppose that for some constants $C_{\mathrm{base}} \ge 1$ and $a_1, a_2 \ge 1$, every real-weighted layer $L_1$ on $\tilde{m} \ge 16$ variables of maximum read-degree at most $D \ge 1$ and minimum fan-in $2$, together with $S \sim \mathrm{Bern}(q)^{\tilde{m}}$ for $q \in (\tilde{m}^{-1}, \frac{1}{80 \ln \tilde{m}}]$, admits a conditional distribution $z \mid S$ on $\{\pm 1\}^{\bar{S}}$ satisfying
\begin{align}
\Pr_{S, z}\!\left[|\supp(g) \cap S| \ge 1 \wedge z \in P_g(S)\right] &\;\le\; C_{\mathrm{base}} (\log \tilde{m})^{a_1} D^\beta q \qquad (\forall g \in L_1), \label{eq:step-hyp1} \\
\sum_{g \in L_1} \E_{S, z}\!\left[|\supp(g) \cap S| \cdot \ind{|\supp(g) \cap S| \ge 2 \wedge z \in P_g(S)}\right] &\;\le\; C_{\mathrm{base}} (\log \tilde{m})^{a_2} W_{\mathrm{in}} D^\beta q^2. \label{eq:step-hyp2}
\end{align}
Set $C_{\mathrm{step}} := 20(C_{\mathrm{base}} + 1)$. Let $\mathcal{C}$ be a depth-$k$ ($k \ge 2$) arbitrary-real-weight threshold circuit (allowing skip connections) on $m \ge 32$ variables computing $\pm \PARITY_m$, with bottom incoming wire count $W_{\mathrm{in}}$ and total wire count $W_{\mathrm{tot}} \ge W_{\mathrm{in}}$. Set $D := \max(1, 10 W_{\mathrm{in}} / m)$, and suppose $q \in ((0.9m)^{-1}, \frac{1}{80 \ln m}]$ satisfies
\[
q m \;\ge\; 200 \ln m \qquad \text{and} \qquad C_{\mathrm{step}} (\log m)^{a_2} \, W_{\mathrm{in}} D^\beta\, q^2 \;\le\; 0.1\, q m.
\]
Then there exists a deterministic restriction leaving $m' \ge 0.3\, q m$ surviving variables on which the restricted circuit computes $\pm \PARITY_{m'}$ and simplifies to a depth-$(k - 1)$ arbitrary-real-weight threshold circuit $\mathcal{C}'$ with
\[
W_{\mathrm{in}}(\mathcal{C}') \;\le\; C_{\mathrm{step}} (\log m)^{a_1} \, W_{\mathrm{tot}} D^\beta\, q \qquad \text{and} \qquad W(\mathcal{C}') \;\le\; W_{\mathrm{tot}}.
\]
\end{lemma}

\begin{proof}
\emph{Step 1: Degree pruning and fan-in $\le 1$ preprocessing.}
Fix to $+1$ all input variables whose read-degree into $L_1$ exceeds $D = \max(1, 10 W_{\mathrm{in}} / m)$. At most $m / 10$ variables are fixed, leaving $\tilde{m} \ge 0.9 m \ge 16$ variables of maximum $L_1$-read-degree at most $D$, on which the restricted circuit computes $\pm \PARITY_{\tilde{m}}$. Next, absorb every fan-in-$0$ gate in $L_1$ into higher-layer thresholds, and fold every fan-in-$1$ gate into higher-layer gates, adding its outgoing wires to the skip-wire set $\mathcal{W}_{\mathrm{skip}}$ (which initially contains all direct $L_0 \to L_{\ge 2}$ wires) and merging parallel edges by summing their real weights (deleting zero-weight edges). This preserves $W_{\mathrm{out}}(L_1) + |\mathcal{W}_{\mathrm{skip}}| \le W_{\mathrm{tot}}$, does not increase $W_{\mathrm{in}}$ or $D$, and ensures every remaining gate $g \in L_1$ has fan-in $f_g \ge 2$.

\medskip\noindent\emph{Step 2: Joint Markov selection.}
Since $q > (0.9 m)^{-1} \ge \tilde{m}^{-1}$, $q \le \frac{1}{80\ln m} \le \frac{1}{80\ln \tilde{m}}$, and $q \tilde{m} \ge 0.9 q m \ge 180 \ln m$, sample $(S, z)$ on the $\tilde{m}$ variables as in~\eqref{eq:step-hyp1}--\eqref{eq:step-hyp2}. Define
\begin{align*}
Y_1 &\;:=\; \sum_{g \in \mathcal{G}_{\ge 2}} |\supp(g) \cap S| \cdot \ind{z \in P_g(S)}, \\
Y_2 &\;:=\; \sum_{g \in \mathcal{G}_{=1}} \outdeg(g) \cdot \ind{z \in P_g(S)}, \\
Y_3 &\;:=\; \text{number of skip wires in } \mathcal{W}_{\mathrm{skip}} \text{ whose input variable lands in } S.
\end{align*}
By~\eqref{eq:step-hyp1}--\eqref{eq:step-hyp2} and linearity of expectation,
\[
\E[Y_1] \le C_{\mathrm{base}} (\log m)^{a_2} W_{\mathrm{in}} D^\beta q^2, \quad
\E[Y_2] \le C_{\mathrm{base}} (\log m)^{a_1} W_{\mathrm{out}}(L_1) D^\beta q, \quad
\E[Y_3] \le |\mathcal{W}_{\mathrm{skip}}| D^\beta q.
\]
By Lemma~\ref{lem:chernoff}(1),
\[
\Pr[|S| < 0.4 q m] \;\le\; \Pr\!\left[\mathrm{Bin}(\tilde{m}, q) < \frac{4}{9}\tilde{m} q\right] \;\le\; \exp\!\left(-\frac{25}{162}\tilde{m} q\right) \;<\; 0.1.
\]
By Markov's inequality, each event $\{Y_i > 10\,\E[Y_i]\}$ ($i = 1, 2, 3$) has probability at most $0.1$. Since $0.1 + 3 \cdot 0.1 = 0.4 < 1$, there exists a deterministic pair $(S, z)$ with $|S| \ge 0.4 q m$, $Y_1 \le 10\,\E[Y_1] \le 0.1 q m$, $Y_2 \le 10\,\E[Y_2]$, and $Y_3 \le 10\,\E[Y_3]$.

\medskip\noindent\emph{Step 3: Eliminating $L_1$.}
Fix to $+1$ every surviving variable in $S$ belonging to $\supp(g)$ for any active gate $g \in \mathcal{G}_{\ge 2}$ ($z \in P_g(S)$). This fixes at most $Y_1 \le 0.1 q m$ variables, leaving $m' \ge 0.3 q m$ variables on which the restricted function is $\pm \PARITY_{m'}$. For every gate $g$ with $z \notin P_g(S)$, $g\upharpoonright_{(S, z)}$ is already constant on all of $\{\pm 1\}^{|S|}$, so fixing additional variables in $S$ cannot reactivate it. Every gate in $L_1$ is thus either constant (absorbed into higher thresholds) or a single literal (folded into higher layers, merging parallel edges). The resulting circuit $\mathcal{C}'$ has depth at most $k - 1$, total wire count $W(\mathcal{C}') \le W_{\mathrm{tot}}$, and
\[
W_{\mathrm{in}}(\mathcal{C}') \;\le\; Y_2 + Y_3 \;\le\; 10(C_{\mathrm{base}} + 1) (\log m)^{a_1} (W_{\mathrm{out}}(L_1) + |\mathcal{W}_{\mathrm{skip}}|) D^\beta q \;\le\; C_{\mathrm{step}} (\log m)^{a_1} W_{\mathrm{tot}} D^\beta q. \qedhere
\]
\end{proof}

\begin{lemma}[Unified $\beta$-Parameterized Multi-Step Iteration]\label{lem:beta-iter}
Under the hypotheses of Lemma~\ref{lem:step} with parameters $\beta \in [0, 1/2]$, $C_{\mathrm{base}} \ge 1$, $a_1, a_2 \ge 1$, define the exponent and log-power recurrences
\begin{align}
\tilde{\Delta}_1(\beta) &:= 1, & \tilde{\Delta}_t(\beta) &:= 1 + \beta\tilde{\Delta}_{t-1}(\beta) + (1+\beta)\sum_{j=1}^{t-2} \tilde{\Delta}_j(\beta) \quad (t \ge 2), \label{eq:beta-delta}\\
b_1(\beta) &:= 0, & e_t(\beta) &:= a_2 + (1+\beta) b_t(\beta), \nonumber \\
& & b_t(\beta) &:= a_1 + \beta b_{t-1}(\beta) + \sum_{j=1}^{t-2} e_j(\beta) \quad (t \ge 2), \label{eq:beta-log}
\end{align}
and set $\Sigma_{d-1}(\beta) := (1+\beta)\sum_{t=1}^{d-1} \tilde{\Delta}_t(\beta)$ and $E_d(\beta) := \sum_{t=1}^{d-1} e_t(\beta)$. Then there exist constants $c(\beta, C_{\mathrm{base}}) > 0$ and $n_0(\beta, C_{\mathrm{base}}, a_1, a_2) \in \N$ (independent of $d$) such that for every $d \ge 2$ and every $n \ge n_0$, any depth-$d$ arbitrary-real-weight threshold circuit (allowing skip connections) computing $\PARITY_n$ has wire count
\[
W \;\ge\; c(\beta, C_{\mathrm{base}}) \cdot \frac{n^{1 + 1/\Sigma_{d-1}(\beta)}}{(\log n)^{(E_d(\beta) + 2) / \Sigma_{d-1}(\beta)}}.
\]
Moreover, for $\beta = 1/2$, $a_1 = 7$, and $a_2 = 8$, we have the exact identity $\frac{15}{2}\Sigma_{d-1}(1/2) - E_d(1/2) = \frac{13}{6}\big(1 - (-\frac{1}{2})^{d-1}\big) \ge \frac{13}{8}$, which improves the denominator to $(\log n)^{15/2}$.
\end{lemma}

\begin{proof}
Write $W = n^{1 + \Delta}$ with $\Delta \ge 0$. Set $C_{\mathrm{step}} := 20(C_{\mathrm{base}} + 1) \ge 40$, $\Lambda_1 := 2 + \ln(10/3) + \ln(100 C_{\mathrm{step}})$, $\Lambda_0 := 2 \Lambda_1 + 10$, and $c(\beta, C_{\mathrm{base}}) := \exp(-(\Lambda_0 + 2)) > 0$. Choose $n_0 \ge 32$ so that for all $n \ge n_0$, $(\log n)^{13/8} \ge 1000 \ln n$ and $100 C_{\mathrm{step}} (\log n)^{a_2} \ge 80 \ln n$. Define prefactors $A_1 := 10$ and, for $t \ge 1$,
\begin{align*}
A_{t+1} &\;:=\; \frac{100 C_{\mathrm{step}}}{3}\, A_t^\beta \cdot (0.3)^{-(t-1)} \prod_{j=1}^{t-1} \left(100 C_{\mathrm{step}} A_j^{1+\beta}\right) \;\ge\; 10, \\
K_d &\;:=\; (0.3)^{-d} \prod_{j=1}^{d-1} \left(100 C_{\mathrm{step}} A_j^{1+\beta}\right).
\end{align*}
Let $\nu_t := \ln A_t$. By induction, $\nu_t \le \Lambda_0 \tilde{\Delta}_t(\beta) - \Lambda_1$ for all $t \ge 1$: for $t = 1$, $\nu_1 = \ln 10 < \Lambda_1 + 10 = \Lambda_0 - \Lambda_1$; assuming the bound holds up to $t$, using $\beta \tilde{\Delta}_t(\beta) + (1+\beta)\sum_{j=1}^{t-1}\tilde{\Delta}_j(\beta) = \tilde{\Delta}_{t+1}(\beta) - 1$ and $\ln(10/3) + \ln(100 C_{\mathrm{step}}) < \Lambda_1$ gives
\begin{align*}
\nu_{t+1} &\;=\; \ln\!\left(\frac{100 C_{\mathrm{step}}}{3}\right) + \beta \nu_t + (t - 1)\big(\ln(10/3) + \ln(100 C_{\mathrm{step}})\big) + (1+\beta)\sum_{j=1}^{t-1} \nu_j \\
&\;\le\; \Lambda_0(\tilde{\Delta}_{t+1}(\beta) - 1) - \beta \Lambda_1 + \ln\!\left(\frac{100 C_{\mathrm{step}}}{3}\right) + (t - 1)\!\left(\ln(10/3) + \ln(100 C_{\mathrm{step}}) - (1+\beta) \Lambda_1\right) \\
&\;\le\; \Lambda_0 \tilde{\Delta}_{t+1}(\beta) - \Lambda_1,
\end{align*}
because $\Lambda_0 + \beta\Lambda_1 - \ln(100 C_{\mathrm{step}}/3) \ge 2\Lambda_1 + 10 - \ln(100 C_{\mathrm{step}}) > \Lambda_1$ and $\ln(10/3) + \ln(100 C_{\mathrm{step}}) - (1+\beta)\Lambda_1 < 0$. Consequently,
\begin{equation}\label{eq:Kd-bound}
\ln K_d \;=\; d\ln(10/3) + (d - 1)\ln(100 C_{\mathrm{step}}) + (1+\beta)\sum_{j=1}^{d-1} \nu_j \;\le\; (\Lambda_0 + 2)\Sigma_{d-1}(\beta),
\end{equation}
so $K_d^{-1} c(\beta, C_{\mathrm{base}})^{-\Sigma_{d-1}(\beta)} \ge 1$.

For $\beta = 1/2$, $a_1 = 7$, $a_2 = 8$, set $U_t := b_t(1/2) + \frac{16}{3}$, so $e_t(1/2) = \frac{3}{2} U_t$. Solving $U_t - \frac{3}{2} U_{t-1} - U_{t-2} = 0$ ($t \ge 3$) with $U_1 = \frac{16}{3}$ and $U_2 = \frac{37}{3}$ gives $U_t = 3 \cdot 2^t - \frac{2}{3}(-\frac{1}{2})^{t-1}$. Subtracting from $\frac{15}{2}\tilde{\Delta}_t = 3\cdot 2^t + \frac{3}{2}(-\frac{1}{2})^{t-1}$ yields $\frac{15}{2}\tilde{\Delta}_t - U_t = \frac{13}{6}(-\frac{1}{2})^{t-1}$, and summing over $t = 1, \dots, d-1$ gives
\begin{equation}\label{eq:Ed-bound}
\frac{15}{2}\Sigma_{d-1}(1/2) - E_d(1/2) \;=\; \frac{13}{6}\!\left(1 - \left(-\frac{1}{2}\right)^{d-1}\right) \;\ge\; \frac{13}{8}.
\end{equation}
Suppose for contradiction that $n^{1 - \Sigma_{d-1}(\beta)\Delta} \ge c(\beta, C_{\mathrm{base}})^{-\Sigma_{d-1}(\beta)} (\log n)^{E_d(\beta) + 2}$ (or $(\log n)^{\frac{15}{2}\Sigma_{d-1}(1/2)}$ when $\beta = 1/2$). At step $t$ with $q_t := (100 C_{\mathrm{step}} (\log n)^{a_2} D_t^{1+\beta})^{-1}$, all five hypotheses of Lemma~\ref{lem:step} hold:
\begin{enumerate}
\item $q_t m_{t-1} \ge K_d^{-1} n^{1 - \Sigma_{d-1}(\beta)\Delta} / (\log n)^{E_d(\beta)} \ge (\log n)^{13/8} \ge 1000\ln n \ge 200 \ln m_{t-1}$ (using~\eqref{eq:Kd-bound} and either $(\log n)^2 \ge (\log n)^{13/8}$ or~\eqref{eq:Ed-bound});
\item $m_{t-1} \ge q_t m_{t-1} \ge 1000\ln n \ge 32$;
\item $q_t \ge \frac{1000\ln n}{m_{t-1}} > (0.9 m_{t-1})^{-1}$;
\item $q_t \le \frac{1}{100 C_{\mathrm{step}} (\log n)^{a_2}} \le \frac{1}{80 \ln n} \le \frac{1}{80 \ln m_{t-1}}$;
\item $C_{\mathrm{step}} (\log m_{t-1})^{a_2} W_{\mathrm{in}}(\mathcal{C}^{(t-1)}) D_t^\beta q_t^2 \le \frac{1}{10} C_{\mathrm{step}} (\log n)^{a_2} D_t^{1+\beta} m_{t-1} q_t^2 = \frac{1}{1000} q_t m_{t-1} \le 0.1 q_t m_{t-1}$.
\end{enumerate}
Applying Lemma~\ref{lem:step} cancels $q_t$ in $D_{t+1} = \max(1, 10 W_{\mathrm{in}}(\mathcal{C}^{(t)}) / m_t) \le \frac{100 C_{\mathrm{step}}(\log n)^{a_1}}{3} \frac{W D_t^\beta}{m_{t-1}} \le A_{t+1} (\log n)^{b_{t+1}(\beta)} n^{\tilde{\Delta}_{t+1}(\beta)\Delta}$, closing the induction and leaving a single threshold gate computing $\pm \PARITY_{m_{d-1}}$ on $m_{d-1} \ge 300\ln n \ge 2$ variables, a contradiction.
\end{proof}

\begin{lemma}[Depth-Two Termination]\label{lem:terminal-iteration}
Assume the hypotheses of Lemma~\ref{lem:beta-iter}. With the recurrences in~\eqref{eq:beta-delta}--\eqref{eq:beta-log}, put
\begin{align}
\Sigma^\star_{d-1}(\beta)&=\tilde{\Delta}_{d-1}(\beta)+(1+\beta)\sum_{t=1}^{d-2}\tilde{\Delta}_t(\beta),\label{eq:terminal-sigma}\\
J_d(\beta)&=b_{d-1}(\beta)+1+\sum_{t=1}^{d-2}e_t(\beta).\label{eq:terminal-log}
\end{align}
There exist $c>0$ and $n_0\in\N$, depending only on the parameters of Lemma~\ref{lem:beta-iter} and not on $d$, such that for $n\ge n_0$ and $d\ge 2$,
\[
W\ge c\frac{n^{1+1/\Sigma^\star_{d-1}(\beta)}}{(\log n)^{J_d(\beta)/\Sigma^\star_{d-1}(\beta)}}.
\]
\end{lemma}

\begin{proof}
By~\cite{WZ26}, there are absolute constants $m_{\mathrm{WZ}}\ge32$ and $\kappa\in(0,1)$ such that $S(m-1)\ge 2\kappa m/\log m$ for $m\ge m_{\mathrm{WZ}}$. Thus Lemma~\ref{lem:ps94-skip} gives $W\ge \kappa n^2/\log n$ at $d=2$, as claimed. It also shows that if a reduced depth-two circuit on $m\le n$ inputs has $D=\max(1,10W_{\mathrm{in}}/m)$, then $D\ge\kappa m/\log n$.

Assume $d\ge3$, let $r=d-2$, $\ell=\log n$, and write $W=n^{1+\Delta}$, with $\Delta\ge0$. In this proof suppress the argument $\beta$ of the recurrences. Define $D_t=\max(1,10W_{\mathrm{in}}(\mathcal C^{(t-1)})/m_{t-1})$ and $q_t=(100 C_{\mathrm{step}}\ell^{a_2}D_t^{1+\beta})^{-1}$ as in Lemma~\ref{lem:beta-iter}, where $m_0=n$. Take $n_0$ large enough that $300\ln n\ge m_{\mathrm{WZ}}$ for $n\ge n_0$.

The induction of Lemma~\ref{lem:beta-iter}, stopped at $t=r$, gives
\[
D_t\le A_t\ell^{b_t}n^{\tilde{\Delta}_t\Delta},
\qquad m_t\ge(0.3)^t n\prod_{j=1}^t q_j
\]
whenever the hypotheses of Lemma~\ref{lem:step} hold at the relevant steps. The prefactors $A_t$ satisfy the same recurrence and $\ln A_t\le \Lambda_0\tilde{\Delta}_t$ as in the preceding proof. Put
\[
B_d=(0.3)^{-r}\prod_{t=1}^r(100 C_{\mathrm{step}}A_t^{1+\beta}),
\qquad K_d^\star=\kappa^{-1}A_{r+1}B_d .
\]
Since $\ln A_t\le \Lambda_0\tilde{\Delta}_t$ and $\tilde{\Delta}_t\ge 1$, there is a constant $C_1$ independent of $d$ with $\ln K_d^\star\le C_1\Sigma^\star_{d-1}$. Choose $c\le\min(\kappa,e^{-C_1})$.

Suppose the claimed bound fails. Then
\[
n^{1-\Sigma^\star_{d-1}\Delta}>c^{-\Sigma^\star_{d-1}}\ell^{J_d}.
\]
To justify the induction, at step $t\le r$ the bounds up to $D_t$ imply
\[
q_t m_{t-1}\ge B_d^{-1}
\frac{n^{1-(1+\beta)\sum_{j=1}^{r}\tilde{\Delta}_j\Delta}}
{\ell^{\sum_{j=1}^{r} e_j}} > \ell^{b_{r+1}+1}.
\]
Here we bounded each prefix by the full product of its upper bounds; all omitted factors in the denominator are at least one. The last inequality uses $K_d^\star\ge B_d$ and the contradiction hypothesis. Because $b_{r+1}\ge a_1\ge1$, the right-hand side is at least $\ell^2$. By increasing $n_0$ independently of depth, we have $\ell^2\ge1000\ln n$, $m_{t-1}\ge32$ and $q_t>(0.9m_{t-1})^{-1}$. The upper bound on $q_t$ and the bound on the expected number of active multi-variable wires are exactly those in the proof of Lemma~\ref{lem:beta-iter}. Thus Lemma~\ref{lem:step} applies and its output gives the bound on $D_{t+1}$ by the same recurrence. This establishes the induction without assuming any future restriction exists.

After $r$ steps at least $300\ln n$ variables remain, so the circuit cannot have depth less than two. At depth two, $m_r\le \kappa^{-1}\ell D_{r+1}$. Substituting the bounds for $m_r$ from below and $D_{r+1}$ from above yields
\[
n^{1-\Sigma^\star_{d-1}\Delta}\le K_d^\star \ell^{J_d}
\le c^{-\Sigma^\star_{d-1}}\ell^{J_d},
\]
a contradiction.
\end{proof}

\begin{proof}[Proof of Theorem~\ref{thm:main}]
Apply Lemma~\ref{lem:terminal-iteration} with $\beta=1/2$, $a_1=7$, $a_2=8$, and $C_{\mathrm{base}}=C_{\mathrm{ss}}$, as permitted by Theorem~\ref{thm:single-step}. Put $\rho=-1/2$. Solving the exponent recurrence gives
\[
\tilde{\Delta}_t=\frac25\,2^t+\frac15\rho^{t-1},
\qquad
\Sigma^\star_{d-1}=\tilde{\Delta}_{d-1}+\tfrac32\sum_{t=1}^{d-2}\tilde{\Delta}_t
=2^{d-1}-1.
\]
As in Lemma~\ref{lem:beta-iter}, set $U_t=b_t(1/2)+16/3$, so $e_t(1/2)=3U_t/2$ and $15\tilde{\Delta}_t/2-U_t=(13/6)\rho^{t-1}$. Consequently
\begin{align*}
\frac{15}{2}\Sigma^\star_{d-1}-J_d(1/2)
&=\frac32\sum_{t=1}^{d-2}\left(\frac{15}{2}\tilde{\Delta}_t-U_t\right)
+\frac{15}{2}\tilde{\Delta}_{d-1}-U_{d-1}+\frac{16}{3}-1\\
&=\frac{13}{6}(1-\rho^{d-2})+\frac{13}{6}\rho^{d-2}+\frac{13}{3}
=\frac{13}{2}.
\end{align*}
This proves~\eqref{eq:main-wire}, including the depth-two case. For fixed $d$, $1/(2^{d-1}-1)>2^{1-d}$ absorbs the logarithmic factor and the constant for sufficiently large $n$.
\end{proof}

\begin{corollary}[Super-Constant Depth Wire Lower Bound]\label{cor:superconst}
For all sufficiently large $n$ and every $d \le \log\log n - \log\log\log n - 2$, any depth-$d$ arbitrary-real-weight threshold circuit computing $\PARITY_n$ requires $W \ge \Omega(n \sqrt{\log n})$ wires.
\end{corollary}

\begin{proof}
Because $c > 0$ and $n_0$ in Theorem~\ref{thm:main} are independent of $d$, whenever $\Sigma^\star_{d-1} \le \frac{1}{8}\frac{\log n}{\log\log n}$ we have $n^{1/\Sigma^\star_{d-1}} \ge (\log n)^8$, so Theorem~\ref{thm:main} yields $W \ge c\, n \sqrt{\log n}$. Since $\Sigma^\star_{d-1}=2^{d-1}-1<2^{d-1}$, the stated range ensures $\Sigma^\star_{d-1}\le \log n/(8\log\log n)$.
\end{proof}

\begin{remark}[Transfer to the Word Problem Over $S_5$]
Encoding each permutation in $S_5$ with $7$ bits and mapping $x_i = +1$ to the identity permutation and $x_i = -1$ to a fixed transposition reduces $\PARITY_n$ to an $N = 7n$-bit instance of the $S_5$ word problem~\cite{Bar89} with at most as many wires after merging parallel edges, yielding $\Omega(N^{1+1/\Sigma^\star_{d-1}}/(\log N)^{15/2})$ wires. Because $\PARITY_n$ admits $n^{1+O(\phi^{-d})}$-wire circuits with $\phi \approx 1.618 > e^{1/4}$, lowering the $S_5$ decay base below $e^{1/(k d_0)}$ for the bootstrapping threshold of~\cite{AK10,CT19} requires exploiting the non-commutative structure of $S_5$.
\end{remark}

\section{Proofs for Gate Counts, Threshold Formulas, and Bounded Fan-Out}\label{app:gates-formulas}

\begin{corollary}[Gate-Count Lower Bound]\label{cor:gates}
There exist absolute constants $c_* > 0$, $n_{\mathrm{g}} = 32$, and $n_1 \in \N$ (independent of $d$) such that for every depth $d = d(n) \ge 2$, if a depth-$d$ arbitrary-real-weight threshold circuit $\mathcal{C}$ (allowing skip connections) computes $\PARITY_n$ with internal layer gate counts $G_1, \dots, G_{d-1}$ ($|L_d| = 1$, total gate count $G = 1 + \sum_{t=1}^{d-1} G_t$), and $J := \{t \in [d-1] : G_t \ge 1\}$ has size $d' - 1 := |J| \ge 1$, then for all $n \ge n_{\mathrm{g}}$,
\begin{equation}\label{eq:gate-prod}
\prod_{t \in J} G_t \;\ge\; \frac{c_*^{d'-1}\, n^{2/3}}{(\log n)^{\frac{14}{3}(d'-1) + \frac{2}{3}}},
\end{equation}
and consequently
\begin{equation}\label{eq:gate-sum}
G \;\ge\; 1 + c_* (d'-1) \cdot \frac{n^{\frac{2}{3(d'-1)}}}{(\log n)^{\frac{14}{3} + \frac{2}{3(d'-1)}}} \;\ge\; 1 + c_* \cdot \frac{n^{\frac{2}{3(d-1)}}}{(\log n)^{\frac{14}{3} + \frac{2}{3(d-1)}}}.
\end{equation}
Moreover, for all $n \ge n_1$, the bound~\eqref{eq:gate-sum} strictly exceeds the $(n/2)^{\frac{1}{2(d-1)}}$ bound of~\cite{IPS97} whenever $2 \le d \le \frac{\log n}{29 \log\log n}$.
\end{corollary}

\begin{proof}
Since $\PARITY_n$ ($n \ge 2$) is not computable by a single threshold gate, $J \neq \emptyset$ and $2 \le d' \le d$. Deleting empty internal layers $t \notin J$ and re-indexing gives a depth-$d'$ circuit $\mathcal{C}^{(0)}$ computing $\PARITY_n$ with $G_1, \dots, G_{d'-1} \ge 1$.

Let $C_{\mathrm{ss}} \ge 1$ be the constant from Theorem~\ref{thm:single-step}, set $K := \max(80, 10 C_{\mathrm{ss}})$, $c_* := (200 K)^{-2/3}$, and $n_{\mathrm{g}} := 32$. Suppose for contradiction that~\eqref{eq:gate-prod} fails, and set $q_t := (K (\log n)^7 G_t^{3/2})^{-1}$ for $t \in [d'-1]$. Using $c_*^{3/2} = (200 K)^{-1}$ and $d' \ge 2$,
\begin{equation}\label{eq:gate-contra}
0.5^{d'-2}\, n \prod_{t=1}^{d'-1} q_t \;=\; \frac{0.5^{d'-2}\, n}{K^{d'-1} (\log n)^{7(d'-1)} \big(\prod_{t=1}^{d'-1} G_t\big)^{3/2}} \;>\; 2 \cdot 100^{d'-1} \log n \;\ge\; 100 \ln n.
\end{equation}
By induction for $t = 1, \dots, d'-1$, we construct a depth-$\le (d'-t)$ circuit $\mathcal{C}^{(t)}$ computing $\pm \PARITY_{m_t}$ such that $m_t \ge 0.5^t n \prod_{j=1}^t q_j$ (with $m_0 := n$) and each remaining internal layer $b > t$ has at most $G_b$ gates.

At step $t$, absorb fan-in-$0$ gates in $L_t$ into higher thresholds and fold fan-in-$1$ gates into skip wires (merging parallel edges and deleting zero-weight edges). Let $\tilde{L}_t$ be the remaining gates of fan-in at least $2$, with $|\tilde{L}_t| \le G_t$. If $\tilde{L}_t = \emptyset$, deleting $L_t$ gives $\mathcal{C}^{(t)}$ on $m_t := m_{t-1} \ge 0.5 q_t m_{t-1}$ variables. Otherwise, every variable has read-degree at most $D_t := G_t \ge 1$ in $\tilde{L}_t$ with no pruning. Since $m_0 = n \ge 32$ and, for $t \ge 2$, $m_{t-1} \ge 0.5 q_{t-1} m_{t-2} \ge 50 \ln n \ge 32$, we always have $m_{t-1} \ge 32 > 16$; moreover, by~\eqref{eq:gate-contra} and $q_j \le 1$, $q_t m_{t-1} \ge 100 \ln n \ge 100 \ln m_{t-1}$, whence $q_t > m_{t-1}^{-1}$ and $q_t \le (80\ln m_{t-1})^{-1}$. Sampling $S_t \sim \mathrm{Bern}(q_t)^{m_{t-1}}$ and $(\alpha, z_t) \sim \mathcal{D}_{\mathrm{MB}}(\tilde{L}_t, S_t)$, let $N_t := \sum_{g \in \tilde{L}_t} \ind{|\supp(g) \cap S_t| \ge 1 \wedge z_t \in P_g(S_t)}$. By Theorem~\ref{thm:single-step}(1),
\[
\E[N_t] \;\le\; |\tilde{L}_t| \cdot C_{\mathrm{ss}} (\log m_{t-1})^7 \sqrt{G_t}\, q_t \;\le\; \frac{C_{\mathrm{ss}}}{K} \;\le\; 0.1.
\]
By Markov's inequality, $\Pr[N_t \ge 1] \le 0.1$, and by Lemma~\ref{lem:chernoff}(1), $\Pr[|S_t| < 0.5 q_t m_{t-1}] \le e^{-q_t m_{t-1}/8} < 0.1$. A union bound yields a deterministic $(S_t, z_t)$ with $N_t = 0$ (all gates in $\tilde{L}_t$ collapse to constants) and $m_t := |S_t| \ge 0.5 q_t m_{t-1}$.

After $d'-1$ steps, $\mathcal{C}^{(d'-1)}$ is a single threshold gate computing $\pm \PARITY_{m_{d'-1}}$ on $m_{d'-1} \ge 50 \ln n \ge 2$ variables, a contradiction. Thus~\eqref{eq:gate-prod} holds. AM--GM gives the first inequality in~\eqref{eq:gate-sum}; the second follows because $d' \le d$, $(n/\log n)^{\frac{2}{3x}}$ is decreasing in $x > 0$ (for $n \ge 16$), and $d' - 1 \ge 1$. Finally, $\chi(d) := (\log n)^{-14/3} (n / \log^4 n)^{\frac{1}{6(d-1)}}$ is strictly decreasing in $d \ge 2$ for large $n$, and $G / (n/2)^{\frac{1}{2(d-1)}} \ge c_* \chi(d) \ge c_* \chi(d_{\max}') = c_*(1 - o(1))(\log n)^{1/6} > 1$ at $d_{\max}' := \frac{\log n}{29 \log\log n}$ for all $n \ge n_1$.
\end{proof}

\begin{corollary}[Gate Count with Depth-Two Termination]\label{cor:no-io-skip-gates}
There are absolute constants $c_{\mathrm g}>0$ and $n_{\mathrm g}$ independent of $d$ such that any depth-$d$ arbitrary-real-weight threshold circuit computing $\PARITY_n$ with arbitrary skip connections, for $d\ge 2$ and $n\ge n_{\mathrm g}$, has gate count
\[
G\ge 1+c_{\mathrm g}\frac{n^{2/(3d-4)}}{(\log n)^{(14d-26)/(3d-4)}} .
\]
In particular, the bounds at depths two, three and four are $\Omega(n/\log n)$, $\Omega(n^{2/5}/\log^{16/5} n)$, and $\Omega(n^{1/4}/\log^{15/4} n)$, respectively.
\end{corollary}

\begin{proof}
Delete empty internal layers and re-index, so the remaining depth is $d'\le d$ with all internal gate counts $G_t\ge1$. We may assume $d'\ge2$ since parity on two or more variables is not a threshold function. Write $r=d'-2$, $\ell=\log n$, $K=\max(80,10C_{\mathrm{ss}})$, and $q_t=(K\ell^7G_t^{3/2})^{-1}$ for $1\le t\le r$. By Lemma~\ref{lem:ps94-skip} and~\cite{WZ26}, there is an absolute $\kappa>0$ so a depth-two parity circuit on $m\le n$ inputs with $m$ sufficiently large has at least $\kappa m/\ell$ bottom gates.

Choose a constant $0<c_0<\min(\kappa,1/1000)$. Suppose
\[
G_{r+1}\prod_{t=1}^{r}G_t^{3/2} < \frac{c_0 n}{(2K)^r\ell^{7r+1}}.
\]
Then the planned survivor bound
\[
P=0.5^r n\prod_{t=1}^{r}q_t
=\frac{n}{(2K)^r\ell^{7r}\prod_{t=1}^{r}G_t^{3/2}}
>\frac{G_{r+1}\ell}{c_0}
\]
exceeds $100\ln n$. As in the proof of Corollary~\ref{cor:gates}, at each step $t\le r$, after absorbing constant gates and folding fan-in-one gates, the remaining bottom gates have read-degree at most $G_t$. The expected number of active gates is at most $C_{\mathrm{ss}}\ell^7G_t^{3/2}q_t\le0.1$. Since $q_tm_{t-1}\ge 0.5^{t-1}n\prod_{j=1}^{t}q_j\ge 2P$, the concentration bound applies and a deterministic restriction makes all these active gates constant while retaining at least $0.5q_tm_{t-1}$ variables. No additional gates are introduced in later layers. A bottom layer that is already empty can simply be deleted. Inductively, after $r$ steps we have a circuit of depth at most two with at least $P$ inputs. For sufficiently large $n$ it has depth exactly two, so Lemma~\ref{lem:ps94-skip} yields $G_{r+1}\ge\kappa P/\ell>G_{r+1}$, a contradiction. This also covers $r=0$ by the same depth-two bound.

Put $A=1+3r/2$. Since every $G_t\le G-1$, we conclude
\[
(G-1)^A\ge G_{r+1}\prod_{t=1}^rG_t^{3/2}
\ge \frac{c_0n}{(2K)^r\ell^{7r+1}}.
\]
Taking $A$-th roots gives an absolute prefactor bounded below independently of $r$, since $r/A\le2/3$ and $1/A\le1$. The resulting factor $n^{1/A}/\ell^{(7r+1)/A}=\ell^{-14/3}(n\ell^{11/3})^{1/A}$ decreases as $d'$ increases. Substituting $d$ for $d'\le d$ proves the claim.
\end{proof}

\begin{corollary}[Bounded-Fan-Out Wire Lower Bound]\label{cor:bounded-fanout}
There exist absolute constants $c'>0$ and $n_{\mathrm f}$ independent of $d$ and $\Phi$ such that for every $n\ge n_{\mathrm f}$, $d\ge2$, and $\Phi\ge1$, any depth-$d$ arbitrary-real-weight threshold circuit $\mathcal C$ with arbitrary skip connections and maximum internal fan-out at most $\Phi$, computing $\PARITY_n$, satisfies
\begin{align}
W(\mathcal C)\ge\mathsf L(\mathcal C)
&\ge c'\Phi^{-\frac{(d-2)(3d-5)}{2(3d-4)}}
\frac{n^{1+2/(3d-4)}}{(\log n)^{(16d-30)/(3d-4)}}\label{eq:fanout-leaf-lb}\\
&\ge c'\Phi^{-(d-2)/2}\frac{n^{1+2/(3d-4)}}{(\log n)^{(16d-30)/(3d-4)}}.\nonumber
\end{align}
\end{corollary}

\begin{corollary}[Threshold Formulas Versus Threshold Circuits]\label{cor:sep}
For every fixed $d\ge5$, the leaf count of depth-$d$ arbitrary-real-weight threshold formulas computing parity is at least
\[
\Omega\left(\frac{n^{1+2/(3d-4)}}{(\log n)^{(16d-30)/(3d-4)}}\right).
\]
Strictly layered depth-$d$ circuits with unit weights compute parity with $O(d n^{1+1/(F_{d+1}-1)})$ wires, where $F_t$ are Fibonacci numbers (Proposition~\ref{prop:constructions}). These bounds are polynomially separated by Lemma~\ref{lem:Fd}. The formula bounds at depths five and six are respectively
\[
\Omega\big(n^{13/11}/\log^{50/11}n\big),
\qquad \Omega\big(n^{8/7}/\log^{33/7}n\big),
\]
versus circuit upper bounds $O(n^{8/7})$ and $O(n^{13/12})$.
\end{corollary}

\begin{proof}[Proof of Theorem~\ref{thm:formulas} and Corollaries~\ref{cor:bounded-fanout}--\ref{cor:sep}]
We prove~\eqref{eq:fanout-leaf-lb} for maximum internal fan-out $\Phi\ge1$; taking $\Phi=1$ gives the formula bound. Separation then follows from Proposition~\ref{prop:constructions} and Lemma~\ref{lem:Fd}. Let $\kappa\in(0,1)$ and $m_{\mathrm{WZ}}\ge32$ be absolute constants as in Lemma~\ref{lem:terminal-iteration}. The case $d=2$ follows from $\mathsf L\ge W_{\mathrm{in}}\ge nS(n-1)/2\ge\kappa n^2/\log n$.

For $d\ge3$, set $r=d-2$, $\ell=\log n$, $D_1=10\mathsf L/n\ge10$, where $\mathsf L=\mathsf L(\mathcal C)$. Fix to $+1$ the at most $0.1n$ variables of total leaf count greater than $D_1$. The restricted circuit computes parity up to sign on $m_0\ge0.9n$ variables, each with total leaf count at most $D_1$. Let
\[
D_t=\Phi^{t-1}D_1,\qquad
q_t=(K_{\mathrm f}\ell^8D_t^{3/2})^{-1}\quad(1\le t\le r),\qquad
K_{\mathrm f}=100C_{\mathrm{ss}}.
\]
Set
\[
A=1+\tfrac32r=\tfrac{3d-4}{2},\qquad
B=r+\tfrac34r(r-1)=\tfrac{(d-2)(3d-5)}4 .
\]
Choose $c'$ so that $10c'\le\min(\kappa/1000,(2.5K_{\mathrm f})^{-1})$. Suppose~\eqref{eq:fanout-leaf-lb} fails. Then $D_1^A\Phi^B<(10c')^A n/\ell^{8r+1}$. The planned survivor bound is
\begin{align*}
P&=0.9(0.4)^r n\prod_{t=1}^r q_t\\
&=\frac{0.9n}{(2.5K_{\mathrm f})^r\ell^{8r}D_1^{3r/2}\Phi^{3r(r-1)/4}}\\
&>\frac{0.9\ell D_1\Phi^r}{(2.5K_{\mathrm f})^r(10c')^A}
\ge\frac{900\ell D_1\Phi^r}{\kappa}.
\end{align*}
The final inequality uses $A\ge r+1$ and the choice of $c'$. Thus for all sufficiently large $n$ (independent of $d,\Phi$) the planned bound is greater than $200\ln n$ and $m_{\mathrm{WZ}}$.

Inductively, after $t$ reductions all surviving inputs have total leaf count at most $D_{t+1}$, the internal fan-out is at most $\Phi$, and $m_t\ge0.9(0.4)^t n\prod_{j=1}^t q_j$. At step $t$, first absorb fan-in-zero gates and fold fan-in-one gates, replacing each input wire to a folded gate by at most $\Phi$ input wires. Before folding, the total leaf count of each variable was at most $D_t$. In the remaining bottom layer, only the wires entering gates of fan-in at least two need to be counted, and their read-degree is still at most $D_t$. If this layer is empty it can be deleted. Otherwise, its incoming wire count is at most $D_t m_{t-1}$. By the induction and the bound on $P$, $q_t m_{t-1}\ge P>200\ln n$. Also $q_t>(m_{t-1})^{-1}$ and $q_t\le(80\ln m_{t-1})^{-1}$. Theorem~\ref{thm:single-step}(2) bounds the expected surviving wires in active multi-variable gates by $0.01q_t m_{t-1}$. By Markov and Chernoff we can choose a restriction with at least $0.5q_tm_{t-1}$ survivors and at most $0.1q_t m_{t-1}$ such wires. Fix the variables in these gates and fold the single-literal gates. This leaves at least $0.4q_tm_{t-1}$ variables, and each variable's original bottom wires have been replaced by at most $\Phi$ times as many wires, while its other wires have not increased. Thus the total leaf count of a survivor is at most $\Phi D_t=D_{t+1}$.

At depth two at least $P$ variables remain and Lemma~\ref{lem:ps94-skip} gives
\[
\Phi^rD_1\ge\tfrac12 S(m_r-1)\ge\kappa m_r/\ell\ge\kappa P/\ell.
\]
Substituting $P$ yields $D_1^A\Phi^B\ge 0.9\kappa(2.5K_{\mathrm f})^{-r} n/\ell^{8r+1}$, contradicting the assumed inequality. Taking $A$-th roots gives~\eqref{eq:fanout-leaf-lb}; its second inequality uses $B/A\le r/2$.
\end{proof}

\section{Proofs for the Interior-Rounding Barrier and Conditional Consequences}\label{app:barrier-sapah}

\begin{definition}[Interior Product-Rounding Scheme]\label{def:interior-scheme}
For a margin parameter $\gamma \in (0, 1)$, an \emph{interior product-rounding scheme with margin $\gamma$} takes a threshold layer $L_1$ on $n$ variables and a survival rate $q \in (0, 1)$, samples $S \sim \mathrm{Bern}(q)^n$ independently of $L_1$, chooses (possibly randomly, depending arbitrarily on $S$ and $L_1$) a fractional vector $X \in [-1 + \gamma, 1 - \gamma]^{\bar{S}}$, and samples $z \in \{\pm 1\}^{\bar{S}}$ with independent coordinates conditioned on $(S, X)$ satisfying $\E[z_j \mid S, X] = X_j$ (written $z \sim \pi_X$).
\end{definition}

\begin{proof}[Proof of Theorem~\ref{thm:interior-barrier}]
Fix $\gamma \in (0, 1)$, set $v_\gamma := \gamma(2 - \gamma) > 0$ and $c_0(\gamma) := \frac{1}{4\sqrt{2\pi}} e^{-144 / v_\gamma} > 0$. We prove the exact lower bounds
\begin{align*}
\frac{1}{M}\sum_{g \in L_1} \Pr_{S, z}\!\left[|\supp(g) \cap S| \ge 1 \wedge z \in P_g(S)\right] &\;\ge\; c_0(\gamma) \sqrt{D}\, q, \\
\sum_{g \in L_1} \E_{S, z}\!\left[|\supp(g) \cap S| \cdot \ind{|\supp(g) \cap S| \ge 2 \wedge z \in P_g(S)}\right] &\;\ge\; c_0(\gamma)\, W \sqrt{D}\, q^2,
\end{align*}
for a unit-weight threshold layer $L_1$ with weights in $\{-1, 0, +1\}$, thresholds $\theta_g = 1/2$, fan-in $f = D$, maximum read-degree $D$, gate count $M = \lfloor n/D \rfloor D$, and wire count $W = M D = \Theta(n D)$, whenever $D \ge D_0(\gamma) = \exp(O(1/v_\gamma))$, $n \ge 2D$, and $q \in (0, \frac{1}{10 D}]$.

\paragraph{Step 1: Deterministic square-block construction and spectral norm bound.}
Let $\mathcal{N}$ be a $\frac{1}{4}$-net of the unit sphere $\mathbb{S}^{D-1}$ in Euclidean norm; by a standard volume bound, $|\mathcal{N}| \le 9^D$. For any matrix $Q \in \R^{D \times D}$, let $x, y \in \mathbb{S}^{D-1}$ attain $\|Q\|_{\mathrm{op}} = |\ip{x}{Q y}|$, and pick $u, v \in \mathcal{N}$ with $\|x - u\|_2, \|y - v\|_2 \le 1/4$. The triangle inequality gives $\|Q\|_{\mathrm{op}} \le |\ip{u}{Q v}| + \frac{1}{2}\|Q\|_{\mathrm{op}}$, so $\|Q\|_{\mathrm{op}} \le 2 \max_{u, v \in \mathcal{N}} |\ip{u}{Q v}|$. Sampling $A \in \{\pm 1\}^{D \times D}$ uniformly at random, for fixed $u, v \in \mathcal{N}$ the sum $\ip{u}{A v} = \sum_{i, j=1}^D A_{ij} u_i v_j$ has independent symmetric terms with $\sum_{i, j} (2 u_i v_j)^2 = 4$. Applying Lemma~\ref{lem:hoeffding} with $4\sqrt{D}$ and a union bound over $\mathcal{N} \times \mathcal{N}$ yields $\Pr[\norm{A / \sqrt{D}}_{\mathrm{op}} > 8] \le 2 \cdot 9^{2D} \exp(-8 D) = 2 \exp((4\ln 3 - 8) D) < 1$ for $D \ge 2$. Hence a deterministic $A_0 \in \{\pm 1\}^{D \times D}$ with $\|A_0 / \sqrt{D}\|_{\mathrm{op}} \le 8$ exists.

Partition $[n]$ into $N_{\mathrm{blk}} := \lfloor n/D \rfloor$ disjoint blocks $\mathcal{K}_1, \dots, \mathcal{K}_{N_{\mathrm{blk}}}$ of size $D$. On each block $\mathcal{K}_b$, place $D$ threshold gates with weight matrix $A_b := A_0$ and thresholds $\theta_g := 1/2$, and write $V_b := A_b / \sqrt{D}$.

\paragraph{Step 2: Conditioning on $S$ and submatrix mean concentration.}
Fix any $S \subseteq [n]$ and any block $\mathcal{K}_b$ with $m_b := |\bar{S} \cap \mathcal{K}_b| \ge D/2$. Let $V_{b, \bar{S}} \in \R^{D \times m_b}$ be the column submatrix of $V_b$ indexed by $\bar{S} \cap \mathcal{K}_b$; deleting columns cannot increase operator norm, so $\|V_{b, \bar{S}}\|_{\mathrm{op}} \le 8$. For any $X \in [-1+\gamma, 1-\gamma]^{\bar{S}}$, its block restriction $X_b := X|_{\bar{S} \cap \mathcal{K}_b}$ satisfies $\|X_b\|_2^2 \le D$, so $\sum_{g \in \mathcal{K}_b} \ip{V_{g, \bar{S}}}{X_b}^2 = \|V_{b, \bar{S}} X_b\|_2^2 \le 64 D$. By Markov's inequality, at least $D/2$ gates $g \in \mathcal{G}_b^{\mathrm{mid}} \subseteq \mathcal{K}_b$ satisfy
\begin{equation}\label{eq:mid-mean}
|\mu_g| \;:=\; \abs{\ip{A_{g, \bar{S}}}{X_b}} \;\le\; 8\sqrt{2 D}.
\end{equation}

\paragraph{Step 3: Parity lattice point and active-gate inclusion.}
For $g \in \mathcal{K}_b$, let $Z_g := \sum_{j \in \bar{S} \cap \mathcal{K}_b} A_{g, j} z_j \equiv m_b \pmod 2$, and let $k_0 \in \{0, 1\}$ satisfy $k_0 \equiv m_b \pmod 2$. Whenever $|\mathcal{K}_b \cap S| \ge 1$ and $Z_g = k_0$, choosing $x_j := \pm A_{g, j}$ for $j \in \mathcal{K}_b \cap S$ makes $\ip{A_g}{x} - \frac{1}{2}$ equal $k_0 \pm |\mathcal{K}_b \cap S| - \frac{1}{2}$, which takes both signs, so $\{Z_g = k_0\} \subseteq P_g(S)$.

\paragraph{Step 4: Fourier inversion on $k_0 + 2\Z$.}
Fix $g \in \mathcal{G}_b^{\mathrm{mid}}$ and set $\xi_j := A_{g, j} z_j \in \{\pm 1\}$ for $j \in \bar{S} \cap \mathcal{K}_b$, which are independent with means $\mu_j := A_{g, j} X_j \in [-1+\gamma, 1-\gamma]$ and variances $\sigma_j^2 := 1 - \mu_j^2 \in [v_\gamma, 1]$. The total variance $\sigma_g^2 := \sum_{j \in \bar{S} \cap \mathcal{K}_b} \sigma_j^2$ satisfies $\frac{1}{2} v_\gamma D \le v_\gamma m_b \le \sigma_g^2 \le m_b \le D$. The characteristic function $\psi_j(\omega) := \E[e^{i\omega \xi_j}] = \cos \omega + i \mu_j \sin \omega$ satisfies $|\psi_j(\omega)|^2 = 1 - \sigma_j^2 \sin^2 \omega$, so $|\sin \omega| \ge \frac{2}{\pi}|\omega|$ on $[-\pi/2, \pi/2]$ gives $|\psi_j(\omega)| \le \exp(-\frac{2}{\pi^2}\sigma_j^2 \omega^2)$. Since $Z_g - k_0 \in 2\Z$, Fourier inversion yields
\[
\Pr_{z \sim \pi_X}[Z_g = k_0] \;=\; \frac{1}{\pi} \int_{-\pi/2}^{\pi/2} e^{-i \omega k_0} \prod_{j \in \bar{S} \cap \mathcal{K}_b} \psi_j(\omega)\, \mathrm{d}\omega.
\]
Set $\omega_0 := (\ln D)/\sigma_g$, choosing $D_0(\gamma) = \exp(O(1/v_\gamma))$ so that $\omega_0 \le \frac{1}{10}$, $\frac{4\sqrt{2}(\ln D)^3}{v_\gamma^{3/2}\sqrt{D}} \le \frac{1}{2}$, and remainders below are at most half the main term for $D \ge D_0(\gamma)$. On $|\omega| \in [\omega_0, \pi/2]$, the outer integral has magnitude at most $\exp(-\frac{2}{\pi^2}\ln^2 D)$. On $|\omega| \le \omega_0$, writing $\tilde{\psi}_j(\omega) := e^{-i\omega \mu_j}\psi_j(\omega) = 1 - \frac{1}{2}\sigma_j^2 \omega^2 + \tau_j(\omega)$ with $|\tau_j(\omega)| \le \frac{4}{3}|\omega|^3$ gives $\ln \tilde{\psi}_j(\omega) = -\frac{1}{2}\sigma_j^2 \omega^2 + \varepsilon_j(\omega)$ with $|\varepsilon_j(\omega)| \le 2|\omega|^3$. Summing $\epsilon(\omega) := \sum_j \varepsilon_j(\omega)$ satisfies $|\epsilon(\omega)| \le 2 m_b |\omega|^3 \le \frac{1}{2}$, so $|\prod_j \tilde{\psi}_j(\omega) - e^{-\frac{1}{2}\sigma_g^2 \omega^2}| \le 4 m_b |\omega|^3 e^{-\frac{1}{2}\sigma_g^2 \omega^2}$. Extending the Gaussian integral to $(-\infty, \infty)$ decomposes the inner integral into the main Gaussian term $\frac{2}{\sqrt{2\pi}\,\sigma_g}\exp(-\frac{(\mu_g - k_0)^2}{2\sigma_g^2})$, Gaussian tail error at most $e^{-\frac{1}{2}\ln^2 D}$, and cubic remainder at most $\frac{16 m_b}{\pi \sigma_g^4} \le \frac{64}{\pi v_\gamma^2 D}$. Using $|\mu_g - k_0| \le 12\sqrt{D}$ from~\eqref{eq:mid-mean} gives, for $D \ge D_0(\gamma)$,
\[
\Pr_{z \sim \pi_X}[Z_g = k_0] \;\ge\; \frac{2}{\sqrt{2\pi D}} \exp\!\left(-\frac{144}{v_\gamma}\right) - \frac{64}{\pi v_\gamma^2 D} - 2 e^{-\frac{2}{\pi^2}\ln^2 D} \;\ge\; \frac{c_1(\gamma)}{\sqrt{D}},
\]
where $c_1(\gamma) := \frac{1}{\sqrt{2\pi}} e^{-144/v_\gamma} > 0$.

\paragraph{Step 5: Conditioning on $(S, X)$ and averaging over $S$.}
Conditioned on any $(S, X)$ with $1 \le |\mathcal{K}_b \cap S| \le D/2$, at least $D/2$ gates satisfy $\{Z_g = k_0\} \subseteq P_g(S)$ and the $\frac{c_1(\gamma)}{\sqrt{D}}$ bound, so $\sum_{g \in \mathcal{K}_b} \Pr_{z \sim \pi_X}[z \in P_g(S) \mid S, X] \ge \frac{c_1(\gamma)}{2}\sqrt{D}$. Averaging over $X \mid S$ and then $S$, using $\Pr[1 \le |\mathcal{K}_b \cap S| \le D/2] \ge \frac{1}{2} D q$ and $\E[|\mathcal{K}_b \cap S| \cdot \ind{2 \le |\mathcal{K}_b \cap S| \le D/2}] \ge \frac{1}{2} D^2 q^2$ for $q \le \frac{1}{10 D}$, and summing over all $N_{\mathrm{blk}}$ blocks with $c_0(\gamma) = c_1(\gamma)/4$ completes the proof.
\end{proof}

\begin{remark}[Distinction from Sticky Random Walks and Discrepancy Minimization]\label{rem:sticky}
Theorem~\ref{thm:interior-barrier} requires constant margin $X \in [-1+\gamma, 1-\gamma]^{\bar{S}}$ so $\Var(z_j) \ge v_\gamma > 0$, and does not rule out discrete vertex selection $z \in \{\pm 1\}^{\bar{S}}$. When $D = 2^{2k}$ is an even power of $2$, a Sylvester Hadamard matrix $H_D \in \{\pm 1\}^{D \times D}$ satisfies $\|H_D/\sqrt{D}\|_{\mathrm{op}} = 1 \le 8$, yet any bent function $z \in \{\pm 1\}^D$ satisfies $|\ip{H_{D, g}}{z}| = \sqrt{D}$ for all $g \in [D]$; restricting $z$ to $\bar{S} \cap \mathcal{K}_b$ leaves zero active gates whenever $s := |\mathcal{K}_b \cap S| < (\sqrt{D} - 1/2)/2$ (which holds with high probability for $q \le \frac{1}{10 D}$). Likewise, the two-step interior shift of Sauermann and Xu~\cite{SX25} relies on $M \ll f$ to boost the secondary step size, whereas here $M_{\mathrm{blk}} = D = f$ leaves no rectangular slack. Adapting discrepancy walks~\cite{Banaszczyk98,LM12,Rothvoss14,BDG18} faces non-convex geometry: discrepancy walks stay inside the convex slab intersection $\{x : |\ip{v_i}{x}| \le c_i\} \cap [-1, 1]^n$, whereas plank avoidance must land inside $[-1, 1]^n \setminus \bigcup_{i=1}^M \{|\ip{v_i}{x} - \theta_i| \le \tau\}$, a non-convex complement split into up to $2^M$ chambers.
\end{remark}

\begin{definition}[Sparse Average Plank-Avoidance Hypothesis, $\SAPAH(\beta)$]\label{def:sapah}
For $\beta \in [0, 1/2)$, $\SAPAH(\beta)$ holds if there exist absolute constants $C_{\mathrm{sap}} \ge 1$ and $a_1, a_2 \ge 1$ such that for every integer $m \ge 16$, every arbitrary-real-weight threshold layer $L_1$ on $m$ variables with maximum read-degree at most $D \ge 1$ and every gate of fan-in at least $2$, and every $q \in (m^{-1}, \frac{1}{80 \ln m}]$, when $S \sim \mathrm{Bern}(q)^m$ is sampled independently there exists a conditional distribution $z \mid S$ on $\{\pm 1\}^{\bar{S}}$ satisfying~\eqref{eq:step-hyp1} and~\eqref{eq:step-hyp2} with $C_{\mathrm{base}} = C_{\mathrm{sap}}$ and exponents $a_1, a_2$ (with $a := a_1$ in Theorem~\ref{thm:sapah}(1)).
\end{definition}

\begin{proof}[Proof of Theorem~\ref{thm:sapah}]
Use the exponent and log recurrences of Lemma~\ref{lem:beta-iter} with the parameters of Definition~\ref{def:sapah}. The wire bound is
\[
W\ge c_\beta\frac{n^{1+1/\Sigma^\star_{d-1}(\beta)}}{(\log n)^{J_d(\beta)/\Sigma^\star_{d-1}(\beta)}},
\]
where $\Sigma^\star_{d-1}(\beta)$ and $J_d(\beta)$ are defined in~\eqref{eq:terminal-sigma}--\eqref{eq:terminal-log}.

\medskip\noindent\emph{Part (1): Forward reduction to hypercube edge slicing.}
Let $\mathcal{H}$ be $h := |\mathcal{H}| \le f$ real hyperplanes slicing every edge of $\{\pm 1\}^f$ ($f \ge 2$). Perturb every zero coordinate of each normal vector $w_g$ by a nonzero amount of magnitude less than $\frac{1}{2 f} \min\{|\ip{w_g}{x} - \theta_g| : g \in \mathcal{H},\; x \in \{\pm 1\}^f,\; \ip{w_g}{x} \neq \theta_g\}$, preserving all strict signs on sliced edges while giving every gate exact fan-in $f \ge 2$. Set $N_{\mathrm{blk}} := \lceil 4000 \ln f \rceil$, $N := N_{\mathrm{blk}} f$, and $q := \frac{1}{10 f} \in (N^{-1}, \frac{1}{80 \ln N}]$ for large $f$, and place an independent copy of $\mathcal{H}$ on each of $N_{\mathrm{blk}}$ disjoint blocks $\mathcal{K}_b$ of size $f$ ($M = N_{\mathrm{blk}} h$ gates, read-degree $D = h$). Applying $\SAPAH(\beta)$ with $S \sim \mathrm{Bern}(q)^N$, each block satisfies $\Pr[|S \cap \mathcal{K}_b| = 1] = f q (1-q)^{f-1} \ge \frac{1}{12}$, and whenever $|S \cap \mathcal{K}_b| = 1$ at least one hyperplane in $\mathcal{K}_b$ slices the surviving hypercube edge and stays active. Summing over all $N_{\mathrm{blk}}$ blocks and comparing with~\eqref{eq:step-hyp1} gives $\frac{N_{\mathrm{blk}}}{12} \le C_{\mathrm{sap}} (\log N)^{a_1} (N_{\mathrm{blk}} h)\, h^\beta \cdot \frac{1}{10 f}$, so $h^{1+\beta} \ge \Omega(f / (\log f)^{a_1})$.

\medskip\noindent\emph{Part (2): Multi-step wire lower bound.}
Definition~\ref{def:sapah} gives the hypotheses of Lemma~\ref{lem:terminal-iteration}, proving the displayed bound. Subtracting consecutive terms in~\eqref{eq:beta-delta} shows that $\tilde{\Delta}_1=1$, $\tilde{\Delta}_2=1+\beta$, and $\tilde{\Delta}_t=(1+\beta)\tilde{\Delta}_{t-1}+\tilde{\Delta}_{t-2}$ for $t\ge3$. The larger characteristic root is $\lambda(\beta)$, while the other root has absolute value less than one. Thus $\Sigma^\star_{d-1}(\beta)=\Theta_\beta(\lambda(\beta)^d)$ and the excess wire exponent decays at the stated base. At $\beta=0$ one obtains $\Sigma^\star_{d-1}(0)=F_{d+1}-1$.
\end{proof}

\section{Base \texorpdfstring{$1+\sqrt{2}$}{1+sqrt(2)} Parameter Count and Parity Constructions}\label{app:ips-ps}

\subsection{Parameter Count Behind Base \texorpdfstring{$1+\sqrt{2}$}{1+sqrt(2)}}

Impagliazzo, Paturi, and Saks~\cite{IPS97} proved via circuit-dependent monotone-orientation restrictions that depth-$d$ parity circuits require $d^{-1}(n/11)^{1+1/(\nu_d - 1)}$ wires, where $\nu_1 = 1$, $\nu_2 = 3$, and $\nu_{i+2} = 2\nu_{i+1} + \nu_i$ give $\nu_d - 1 = 2, 6, 16, 40, 98$ for $d = 2, \dots, 6$; Chen, Santhanam, and Srinivasan~\cite{CSS18} proved average-case bounds via uniform restrictions. Under any restriction whose single-step active probability scales as $\Theta(\sqrt{q_t})$ (corresponding to $\beta = 1$ in Lemma~\ref{lem:beta-iter}), a bottom gate of critical fan-in $f \approx 1/q_t$ stays active with probability $\Theta(\sqrt{q_t})$. Balancing $W_{\mathrm{in}} q_t^{3/2} \approx D_t m_{t-1} q_t^{3/2}$ against $q_t m_{t-1}$ forces $q_t \approx D_t^{-2}$, while $W_{\mathrm{in}}(\mathcal{C}^{(t)}) \approx W\sqrt{q_t}$ gives $D_{t+1} \approx W D_t / m_{t-1}$. Writing $W = n^{1+\Delta}$ and $D_t \approx n^{\tilde{\Delta}_t \Delta}$ yields $\tilde{\Delta}_1 = 1$ and $\tilde{\Delta}_t = 2\tilde{\Delta}_{t-1} + \tilde{\Delta}_{t-2}$ ($t \ge 3$) with root $1 + \sqrt{2}$, and $2\sum_{t=1}^{d-1}\tilde{\Delta}_t = \nu_d - 1$.

\subsection{Self-Contained Fibonacci Wire and Gate Constructions}

Write $\wt(x) := \frac{n + \sum_{i=1}^n x_i}{2}$ for $x \in \{\pm 1\}^n$, and let $F_1 = F_2 = 1$, $F_{i+1} = F_i + F_{i-1}$ be the Fibonacci numbers.

\begin{proposition}[Self-Contained Parity Constructions~{\cite{PS94}}]\label{prop:constructions}
For every $n \ge 2$:
\begin{enumerate}
\item For every integer $d \ge 2$, there is a strictly layered depth-$d$ threshold circuit with weights in $\{-1, +1\}$ computing $\pm\PARITY_n$ with at most $16 d\, n^{1 + 1/(F_{d+1} - 1)}$ wires. At $d = 2$, every bottom gate has fan-out~$1$, giving a threshold formula of leaf size $n^2 + n$.
\item For $d = 3$, there is a depth-$3$ threshold circuit with no direct $L_0 \to L_3$ wires, integer weights of magnitude at most $\sqrt{n} + 2$, $O(\sqrt{n})$ gates, and $O(n^{3/2})$ wires computing $\pm\PARITY_n$.
\end{enumerate}
\end{proposition}

\begin{proof}
For part (1), for any integer $v \in \{0, 1, \dots, k\}$, $\sum_{r=1}^k (-1)^{r+1} \ind{v \ge r}$ equals $1$ if $v$ is odd and $0$ if $v$ is even. Set $\varepsilon := 1/(F_{d+1} - 1)$, $n_1 := n$, $n_d := 1$, and $n_i := \lceil n^{\alpha_i} \rceil$ for $2 \le i \le d - 1$, where $\alpha_i := 1 - (F_{i+1} - 1)\varepsilon \in (0, 1)$ ($\alpha_1 := 1, \alpha_d := 0$), so $n^{\alpha_i} \le n_i < 2 n^{\alpha_i}$. In layer~$L_1$, partition the $n_1$ inputs into $n_2$ groups $G_a^{(1)}$ of size $k_a \le \lceil n_1/n_2 \rceil$ and place gates $g^{(1)}_{a, r}(x) := \ind{\wt(x|_{G_a^{(1)}}) \ge r}$ ($r \in [k_a]$), representing group parity implicitly as $y^{(1)}_a := \sum_{r=1}^{k_a} (-1)^{r+1} g^{(1)}_{a, r}$. Inductively for layer~$L_i$ ($2 \le i \le d - 1$), partition $y^{(i-1)}_1, \dots, y^{(i-1)}_{n_i}$ into $n_{i+1}$ groups $G_b^{(i)}$ of size $m_b \le \lceil n_i / n_{i+1} \rceil$ and place gates $g^{(i)}_{b, s} := \ind{\sum_{a \in G_b^{(i)}} y^{(i-1)}_a \ge s}$ ($s \in [m_b]$) with $\pm 1$ wires from $L_{i-1}$, setting $y^{(i)}_b := \sum_{s=1}^{m_b} (-1)^{s+1} g^{(i)}_{b, s}$. Layer~$L_d$ evaluates $\ind{y^{(d-1)}_1 \ge 1}$. Layer~$L_1$ uses $\sum_a k_a^2 \le 2 n^{1+\varepsilon}$ wires (at $d = 2$, $n^2 + n$ formula wires). Each middle layer~$L_i$ uses at most $4 n_{i-1} n_i / n_{i+1} < 16 n^{\alpha_{i-1} + \alpha_i - \alpha_{i+1}} = 16 n^{1+\varepsilon}$ wires since $(F_i - 1) + (F_{i+1} - 1) - (F_{i+2} - 1) = -1$, and $L_d$ uses $n_{d-1} < 2 n^{1+\varepsilon}$ wires, totaling at most $16 d\, n^{1+\varepsilon}$ wires.

For part (2), pick an even integer $m \in [\sqrt{n}, \sqrt{n} + 2]$. Layer~$L_1$ computes $g_j := \ind{\wt(x) \ge j m}$ for $j = 1, \dots, \lfloor n/m \rfloor$, so $v := \wt(x) - m\sum_j g_j = \wt(x) \bmod m$. Layer~$L_2$ computes $h_r := \ind{\wt(x) - m\sum_j g_j \ge r}$ for $r = 1, \dots, m - 1$, and $L_3$ outputs $\ind{\sum_{r=1}^{m-1} (-1)^{r+1} h_r \ge 1} = \ind{v \text{ odd}}$, using $O(\sqrt{n})$ gates, $O(n^{3/2})$ wires, and no $L_0 \to L_3$ wires.
\end{proof}

\begin{lemma}\label{lem:Fd}
For every integer $d \ge 5$, $\frac{1}{F_{d+1}-1}<\frac{2}{3(d-1)}<\frac{2}{3d-4}$.
\end{lemma}

\begin{proof}
The right inequality holds for all $d\ge2$ since $3d-4<3(d-1)$. For the left inequality, $F_6 - 1 = 7 > 6 = \frac{3}{2}(5 - 1)$ at $d = 5$, $F_7 - 1 = 12 > 7.5 = \frac{3}{2}(6 - 1)$ at $d = 6$, and for $d \ge 7$ each step increases $F_{d+1} - 1$ by $F_d \ge F_6 = 8 > \frac{3}{2}$.
\end{proof}

\section{Spectrally Incoherent Layers and Skip-Wire Geometry}\label{app:incoh-sx}

\subsection{Pseudoinverse Shift for Spectrally Incoherent Layers}

\begin{theorem}[Pseudoinverse Shift for Spectrally Incoherent Layers]\label{thm:incoherent}
There exists an absolute constant $C_{\mathrm{inc}} \ge 1$ such that if $A \in \{-1, 0, +1\}^{M \times N}$ ($N \ge 16$) is the weight matrix of a threshold layer $L_1$ with thresholds $\theta \in \R^M$, uniform row fan-in $f$, maximum column degree at most $D$, and
\begin{equation}\label{eq:spec-incoh}
\norm{A A^\top - f I_M}_{\mathrm{op}} \;\le\; \frac{1}{4} f,
\end{equation}
where $f \ge C_{\mathrm{inc}} D \ln^2 N$ and $q \in (0, 1/16]$ satisfies $q \le \frac{1}{C_{\mathrm{inc}}\sqrt{D \ln N}}$, then $M \le N / (C_{\mathrm{inc}} \ln^2 N)$ and for $S \sim \mathrm{Bern}(q)^N$, with probability at least $1 - 2N^{-19}$ over $S$, there exist $X \in [-1/2, 1/2]^{\bar{S}}$ and $z \in \{\pm 1\}^{\bar{S}}$ under which all $M$ gates in $L_1$ become constant.
\end{theorem}

\begin{proof}
Set $C_{\mathrm{inc}} := 2 \cdot 10^9$. Inequality~\eqref{eq:spec-incoh} implies $M \le N$ and $M f = \sum_{j=1}^N \|a_j\|_2^2 \le N D$, whence $M \le N / (C_{\mathrm{inc}} \ln^2 N)$. Let $a_j \in \{-1, 0, +1\}^M$ be column $j$ of $A$ ($\|a_j\|_2^2 \le D$), and $\xi_j := \ind{j \in S} \sim \mathrm{Bern}(q)$. Writing $A_{\bar{S}} A_{\bar{S}}^\top = A A^\top - A_S A_S^\top$, each centered summand $(\xi_j - q) a_j a_j^\top$ has operator norm at most $D$ and variance parameter $v \le \frac{5}{4} q D f$; Lemma~\ref{lem:matrix-bernstein} with $u := \frac{1}{8} f$ gives $\Pr[\norm{A_S A_S^\top - q A A^\top}_{\mathrm{op}} \ge \frac{1}{8} f] \le 2 N \exp(-f / (20 D)) \le N^{-20}$, ensuring $\lambda_{\min}(A_{\bar{S}} A_{\bar{S}}^\top) \ge \frac{3}{8} f$ on $\mathcal{E}_{\mathrm{spec}}$. By Lemma~\ref{lem:chernoff}(2), $\mathcal{E}_{\mathrm{plank}} := \{\forall g \in [M],\; H_g(S) \le 10 f q + 60 \ln N\}$ holds with probability at least $1 - N^{-19}$.

Conditioned on $\mathcal{E}_{\mathrm{spec}} \wedge \mathcal{E}_{\mathrm{plank}}$, set $\tau := 10 f q + 60 \ln N + 10\sqrt{f \ln N}$, sample $b_g \sim \mathrm{Unif}\{\pm 4\tau\}$ independently whenever $|\theta_g| \le 2\tau$ (and $b_g := 0$ otherwise), and set $X := A_{\bar{S}}^\top (A_{\bar{S}} A_{\bar{S}}^\top)^{-1} \mathbf{b}$. Then $A_{\bar{S}} X = \mathbf{b}$ pushes every gate at least $10\sqrt{f\ln N}$ outside its active plank, while every column of $\Pi := (A_{\bar{S}} A_{\bar{S}}^\top)^{-1} A_{\bar{S}}$ satisfies $\|\Pi_{\cdot j}\|_2 \le \frac{8}{3 f}\sqrt{D}$ and $\tau \sqrt{\ln N} \frac{\sqrt{D}}{f} \le \frac{80}{\sqrt{C_{\mathrm{inc}}}} < \frac{1}{500}$, so Lemma~\ref{lem:hoeffding} gives $\Pr_{\mathbf{b}}[\|X\|_\infty \le 1/2] \ge 1 - 2 N^{-24}$. Fixing such an $X$, sampling $z \sim \pi_X$ makes every gate constant with probability at least $1 - 2 N^{-49} > 0$ by Lemma~\ref{lem:hoeffding}.
\end{proof}

\begin{corollary}[Lower Bound for Spectrally Incoherent Depth-$2$ Layers]\label{cor:incoherent-d2}
For all sufficiently large $n$, any depth-$2$ threshold circuit (allowing skip connections) computing $\PARITY_n$ whose bottom layer $L_1$ is a unit-weight spectrally incoherent layer of fan-in $f \ge 100 C_{\mathrm{inc}} \ln^2 n$ and maximum read-degree $D$ satisfying~\eqref{eq:spec-incoh} must satisfy $D > \frac{f}{C_{\mathrm{inc}} \ln^2 n}$ and $W > \frac{f^2}{C_{\mathrm{inc}} \ln^2 n}$.
\end{corollary}

\begin{proof}
If $D \le \frac{f}{C_{\mathrm{inc}} \ln^2 n}$, setting $q := \min\big(\frac{1}{16}, \frac{1}{C_{\mathrm{inc}}\sqrt{D\ln n}}\big)$ gives $q n \ge 100 \ln n$ for large $n$, so Lemma~\ref{lem:chernoff}(1) and Theorem~\ref{thm:incoherent} yield $(S, z)$ with $|S| \ge 50 \ln n \ge 2$ collapsing all of $L_1$ to constants, contradicting $\PARITY_{|S|}$. Since $D \le M$ and $W \ge M f \ge D f$, $W > \frac{f^2}{C_{\mathrm{inc}}\ln^2 n}$ follows.
\end{proof}

\subsection{Skip Connections and Edge Slicing}

\begin{remark}[Direct Edge Slicing Versus Difference Elimination Under Skip Connections]\label{rem:sx25-boundary}
In a depth-$2$ threshold circuit with no $L_0 \to L_2$ wires computing $\PARITY_n$, the $M$ bottom hyperplanes slice every edge of $\{\pm 1\}^n$ directly, so $M\ge S(n)=\Omega(n/\log n)$~\cite{WZ26}. When $L_0 \to L_2$ skip connections are present, the folklore $\lfloor n/2 \rfloor$-gate construction combining bottom gates $h_r(x) := \ind{\wt(x) \ge 2r}$ with top gate $\ind{-\wt(x) + 2\sum_{r=1}^{\lfloor n/2 \rfloor} h_r(x) \ge 0}$ computes $\pm \PARITY_n$ while leaving half of all hypercube edges unsliced. For \emph{wires}, coordinate-difference elimination (Lemma~\ref{lem:ps94-skip},~\cite{PS94}) replaces each gate incident to $x_i$ by two parallel hyperplanes in $\R^{n-1}$ and cancels all skip wires, giving $W_{\mathrm{in}}(\mathcal C)\ge \frac n2 S(n-1)=\Omega(n^2/\log n)$, even with direct skip wires.
\end{remark}

\end{document}